\documentclass[11pt]{article}
\usepackage[T1]{fontenc}
\usepackage[margin=1in]{geometry}
\usepackage{amsmath,amssymb,array,booktabs,graphicx}
\usepackage{placeins}

\usepackage[hidelinks]{hyperref}

\newcommand{\MotionParams}{109,614,691}
\newcommand{\CodecParams}{45,398,928}

\newcommand{\xz}{\mathrm{xz}}

\title{PocketTAKE: Directing Whole-Body Motion\\in the Palm of Your Hand}
\hypersetup{pdftitle={PocketTAKE: Directing Whole-Body Motion in the Palm of Your Hand},
  pdfauthor={Peidong He, Tianjiao Gai, Hongliu Yu}}
\author{Peidong He$^{1,2}$ \quad Tianjiao Gai$^{2}$ \quad Hongliu Yu$^{1,*}$\\[.4em]
  {\small $^{1}$School of Health Science and Engineering,}\\
  {\small University of Shanghai for Science and Technology, Shanghai, China}\\
  {\small $^{2}$LaplaceMate Limited, Hong Kong SAR, China}\\
  {\small \href{mailto:pdhe@laplacemate.com}{\nolinkurl{pdhe@laplacemate.com}} \quad \href{mailto:tianjiaogai@laplacemate.com}{\nolinkurl{tianjiaogai@laplacemate.com}}}\\
  {\small $^{*}$Correspondence: \href{mailto:yhl98@hotmail.com}{\nolinkurl{yhl98@hotmail.com}}}}
\date{December 2026}
\makeatletter
\renewcommand\@maketitle{%
  \newpage
  \null
  \vskip 2em%
  \begin{center}%
  \vspace*{-2.9em}%
  \let \footnote \thanks
    {\LARGE \@title \par}%
    \vskip 1.5em%
    {\large
      \lineskip .5em%
      \begin{tabular}[t]{c}\@author\end{tabular}\par}%
    \vskip 1em%
    {\large \@date}%
  \end{center}%
  \par
  \vskip 1.5em}
\makeatother
\begin{document}
\maketitle

\begin{abstract}

We introduce PocketTAKE (\textbf{T}ext-to-motion with \textbf{A}nchors and \textbf{K}eyframes at the \textbf{E}dge), a system for directing a motion with a Mandarin or English caption, timed poses, or both. Two poses can specify where an action starts and ends without saying what happens in between. Holding the endpoint poses and noise fixed, adding a caption changed whether the character raised its hands: all three stretch trials did so with text, none without. The generator predicts the pelvis explicitly and articulation in four-frame tokens; a separate model completes the fingers. On twelve English directions with eight seeds each, the primary generator satisfies 73 of 96 principal-cue checks, versus 64 for ARDY-Core40 and 68 for Kimodo. It delivers a five-second body clip in 335 ms on an RTX 3060 at 16 denoising steps with cached text. A separate mobile export of the same architecture delivers five seconds of body and finger motion on a OnePlus 10 Pro in 2.421 s from fresh Mandarin, or 0.498 s with a cached cue (eight body steps, warm medians). Only the hand network uses Hexagon. These timings end at the completed clip, not the first playable frame.

\end{abstract}

\section{Introduction}

A director can specify where a hand should finish without prescribing how it gets there. Consider the cue \emph{raise both hands overhead, then lower them}: two endpoint poses with the arms down are equally consistent with stretching and with never raising the arms. Conversely, the caption does not prescribe the exact final wrist positions. Holding the noise and endpoint poses fixed while adding or removing the caption lets us see which part of the motion each input controls.

In filmmaking, another \emph{take} keeps the direction but leaves room for a different performance. PocketTAKE gives the director three inputs: a caption in either language, a spatial anchor for a joint, and a full-body keyframe at a chosen time. It builds on Kimodo's root-to-body denoising and ARDY's explicit root and compressed articulation~\cite{kimodo,ardy}. Unlike ARDY's online generator, it samples a whole clip. We ask whether the motion between pins follows the caption, whether variation across takes survives a check on the requested action, and how long a complete performance takes to deliver on a phone.

\begin{figure}[htbp]\centering
\includegraphics[width=.96\linewidth]{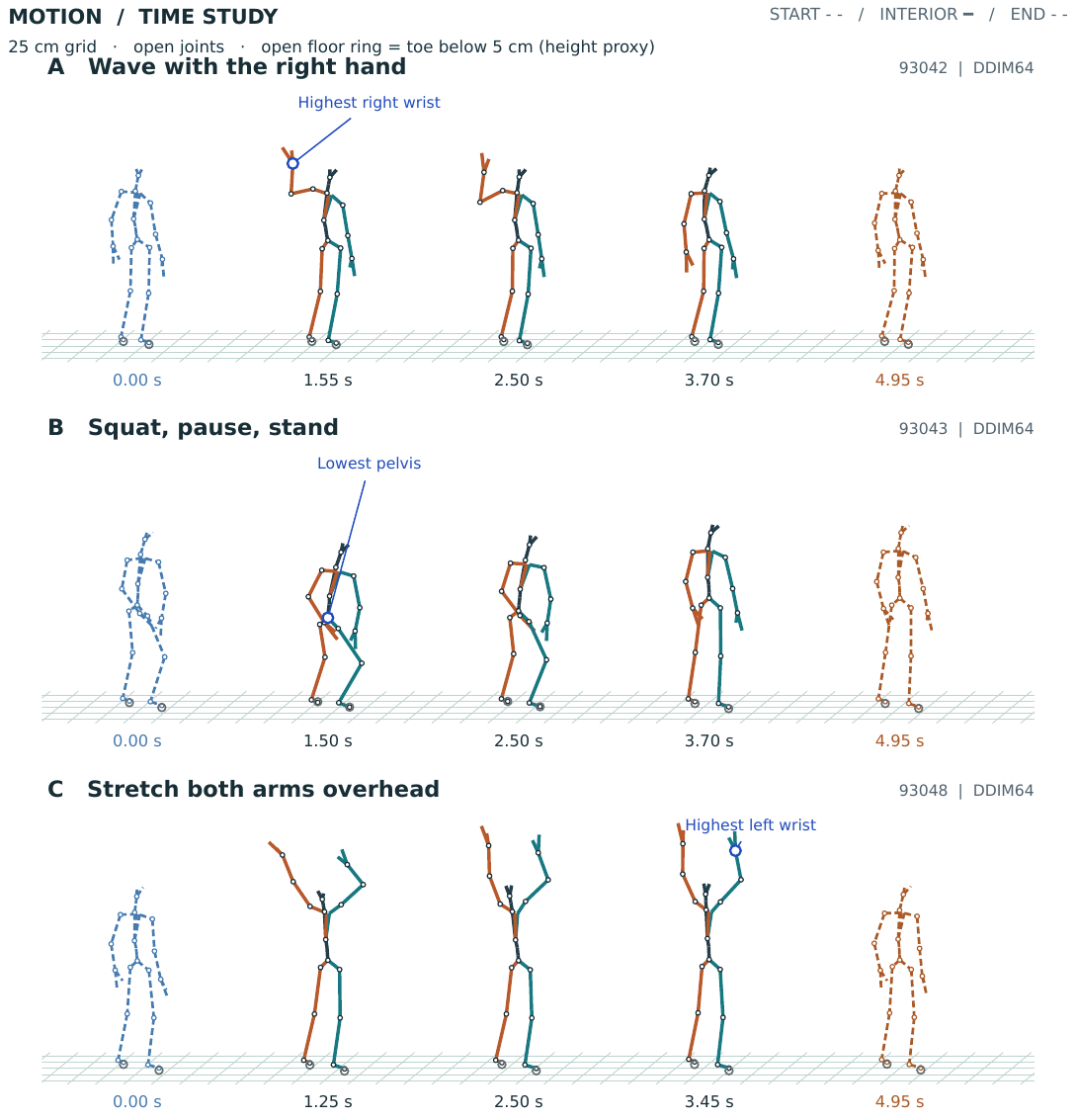}
\caption{Three Mandarin cues, rendered from the primary generator at 64 denoising steps (DDIM64). Titles translate the instructions; they do not certify execution. Circles mark joints on a 25\,cm world grid; hollow grey floor rings mark toes below 5\,cm, a height proxy rather than a contact label. Dashed blue and rust silhouettes are generated start and end frames, not imposed pins; intermediate poses are solid. Time stations are separated on the page, not by world travel. The pelvis is horizontally centred without removing yaw or height. Teal: left; rust: right. No IK. For longer ordered and simultaneous cues with decoder contacts, see Section~\ref{sec:compound}.}\label{fig:takes}
\end{figure}

All main motion-quality and pose-control comparisons use one fixed PocketTAKE checkpoint (Appendix~\ref{app:weights}). Two separate systems tests use the same codec but different generator weights: an earlier model for joining takes and a mobile export for timing. Neither is used to score the primary generator. Figure~\ref{fig:takes} shows both a recognizable raised arm and an under-executed squat. We retain such misses alongside successful takes.

\section{Related Work}
\paragraph{Motion generation.}
HumanML3D is an established text-to-motion benchmark \cite{humanml}. MDM predicts clean motion, enabling geometric losses \cite{mdm}. Kimodo interleaves a global root prediction with a body prediction conditioned on local root dynamics in an explicit motion representation \cite{kimodo}. ARDY is the closest architectural precedent: it already uses four-frame causal body tokens, explicit root coordinates and heading, and interleaved root/body denoising, and studies finite scalar quantization (FSQ) for tokenization \cite{ardy}. Motion Mamba 2.0 explicitly builds on this hybrid representation for recurrent long-horizon generation \cite{motionmamba2}; MotionStreamer also separates causal tokenization from autoregressive synthesis \cite{motionstreamer}. Unlike these streaming systems, our evaluated denoiser operates bidirectionally on a complete clip under a fixed text condition.

\paragraph{Representations and budgets.}
Motion Latent Diffusion generates in a learned motion autoencoder space \cite{mld}; MoMask instead predicts residual-quantized tokens by masked modeling \cite{momask}. SeMoCo gives semantic and kinematic parts of a token separate supervision and quantization paths \cite{semoco}. Frequency-Aware Text-to-Motion Generation uses DCT-based enhancement and frequency attention \cite{frequencyt2m}; our codec instead refines rotations with time-domain residuals. MaskControl controls a masked token generator \cite{maskcontrol}, while RawMo uses no latent codec \cite{rawmo}. HY-Motion scales flow matching for text-conditioned synthesis~\cite{hymotion}. MotionHiFlow progressively refines motion across temporal scales~\cite{motionhiflow}, while Bae et al.\ mask less informative frames and interpolate between sparse keyframes~\cite{sparsekf}. MotionLCM applies latent consistency to controllable human motion~\cite{motionlcm}. Other motion-specific approaches include terminal amplification control~\cite{tacd} and the one-step set distillation of MixiMotion~\cite{miximotion}. We instead vary the number of DDIM updates for one frozen generator, keeping both the output frame rate and the token stride fixed.

\paragraph{Language and control.}
BiHumanML3D and its BiMD baseline specifically study Mandarin--English motion synthesis with paired captions and cross-lingual alignment \cite{bimd}. Our encoder accepts either language, but the budget experiment tests Mandarin only; it does not establish language parity or code-switching ability. T2MBench evaluates adherence to diverse instructions \cite{t2mbench}; a physical metric alone cannot tell whether a lateral step or hand gesture was requested. CondMDI already generates with optional text and sparse keyframes~\cite{condmdi}; accepting both inputs is not itself novel. Our paired test distinguishes motion between identical endpoints from exact output projection, and our separate deployment experiment measures the cost of a fresh bilingual-encoder request. GMD guides synthesis along spatial paths~\cite{gmd}, OmniControl specifies joint targets in space and time~\cite{omnicontrol}, and MoMADiff accepts user-specified keyframes in a masked autoregressive formulation~\cite{momadiff}. We distinguish raw target adherence from an exact hit obtained by projecting the output.

\paragraph{Physical fidelity.}
MDM uses reference contacts to penalize foot motion \cite{mdm}, while ARDY adds contact-weighted foot velocity to tokenizer training \cite{ardy}. PhysDiff projects intermediate motion using physics \cite{physdiff}, and GC-Motion adjusts horizontal root displacements from predicted contacts and foot kinematics during streaming decode \cite{gcmotion}. StepControl uses a prescribed contact schedule as an input condition \cite{stepcontrol}. StableMoFusion corrects foot motion during denoising~\cite{stablemofusion}. Our data audit instead measures an upstream coordinate conversion under fixed rotations and contacts. Optional display correction is evaluated separately and is absent from the sampling-budget table.

\section{Method}
\label{sec:method}
\paragraph{From request to motion.}
At training time a reference body supplies the target token; at inference there is no reference-motion lookup. A request supplies duration, at most one text vector, and any known motion values with their masks. A padding mask determines which frames exist; a constraint mask determines what is known about those frames. The two denoisers update the whole clip together. At readout we decode the final body tokens with the physical root and obtain world joints by forward kinematics (FK). An explicit pose projection can enforce supplied poses; foot locking is a separate optional display operation. Finger rotations, when requested, come from a separately trained HandPrior model conditioned on the generated body, not from the 196-dimensional token. We measure these optional paths separately rather than counting all of them in every timing.

\subsection{Motion representation and codec}
We use a 30-joint SOMA skeleton at 20\,Hz. For frame $i$, the root $r_i$ contains three physical pelvis coordinates and a cosine--sine heading pair; the body state contains 30 rotations in a six-dimensional representation~\cite{rot6d} and four heel/toe contacts. Let $F$ be the requested frame count and $T=\lceil F/4\rceil$. We concatenate the four consecutive root frames of a patch as $R_j\in\mathbb{R}^{20}$ and represent its body/contact state by $B_j\in\mathbb{R}^{196}$. Thus $X_j=[R_j;B_j]\in\mathbb{R}^{216}$. The codec uses temporal causal attention, four-frame patches, and finite scalar quantization \cite{fsq}; the root is not quantized by the codec. The frozen codec used here is the export at 640,000 updates. We train and load the generator in this exact latent space. Matching its dimensionality alone is not sufficient to substitute a different codec.

\paragraph{Detail-refined codec.}
The codec follows the asymmetric conditioning idea of ARDY~\cite{ardy}: the encoder compresses articulation and contact, while the decoder also receives the local dynamics of the explicit root. Our encoder input is rotation and contact rather than a concatenation of rotations, positions, velocities, and contacts; positions and velocities have auxiliary geometry heads. The frozen configuration uses eight causal encoder blocks and eight causal decoder blocks, with four decoder refinement blocks, per-layer root modulation, and a frame-resolution residual refinement. An encoder adapter exposes short-term motion differences and token-boundary dynamics; the decoder applies a gated rotational residual using latent and root dynamics and predicted contact features. These details define the codec used by the whole-clip denoiser. We train the codec before freezing it for generation, not jointly with the denoiser, and do not attribute an end-to-end gain to any individual component without an ablation. PIAE also preserves selected kinematic signals alongside learned features for motion reconstruction~\cite{piae}. In our generation task, the physical root is explicit but unknown at test time unless supplied as a constraint: the root branch must predict it before the body branch can use it.

Unless stated otherwise, generation uses an exponential moving average (EMA) of the trainable generator weights. The generator accepts 20--300 frames (1--15\,s). Binary masks exclude padded frames and their unused channels from objectives, and decode trims padding. A 10-second request corresponds to 50 tokens, with $50\times196$ latent entries and $50\times20$ explicit root entries. A causal decoder can emit decoded patches, but the bidirectional sampler still requires the full clip before that stage. We therefore do not report its patch decoding as first-frame streaming latency.

Appendix~\ref{app:codec} specifies the quantizer interface, frame mask and refinement.

\subsection{Bilingual root/body denoising}
The text conditioner is a motion-adapted Qwen3-Embedding-4B encoder with a low-rank adaptation (LoRA) module \cite{qwen,lora}. The motion network consumes one 2,560-dimensional vector per example; Mandarin and English are alternative views, not concatenated conditions. Duration, starting heading, and motion progress provide temporal context. An intent head provides a text-derived motion cue without retrieving a reference motion at test time.

At noise level $t$, the first transformer predicts clean explicit root tokens $\widehat R_0$. The differences of the predicted pelvis coordinates give planar velocity in the clip frame, not a velocity rotated into the actor's instantaneous heading. This velocity, wrapped heading rate and physical pelvis height condition the body transformer (Eq.~\ref{eq:dyn}). The second transformer predicts $\widehat B_0$. Both run at each denoising step. Their concatenated clean estimate is used for the deterministic denoising diffusion implicit model (DDIM) update \cite{ddim}. Root and Body each have 16 layers, width 512, eight attention heads, and a $4\times$ feed-forward expansion. We use a discrete diffusion process with a cosine noise schedule~\cite{ddpm,iddpm}. Our training grid has 64 noise levels; DDIM8, DDIM16 and DDIM64 use 8, 16 and 64 joint root--body updates, respectively, with the same weights.

\begin{figure}[htbp]\centering
\includegraphics[width=\linewidth]{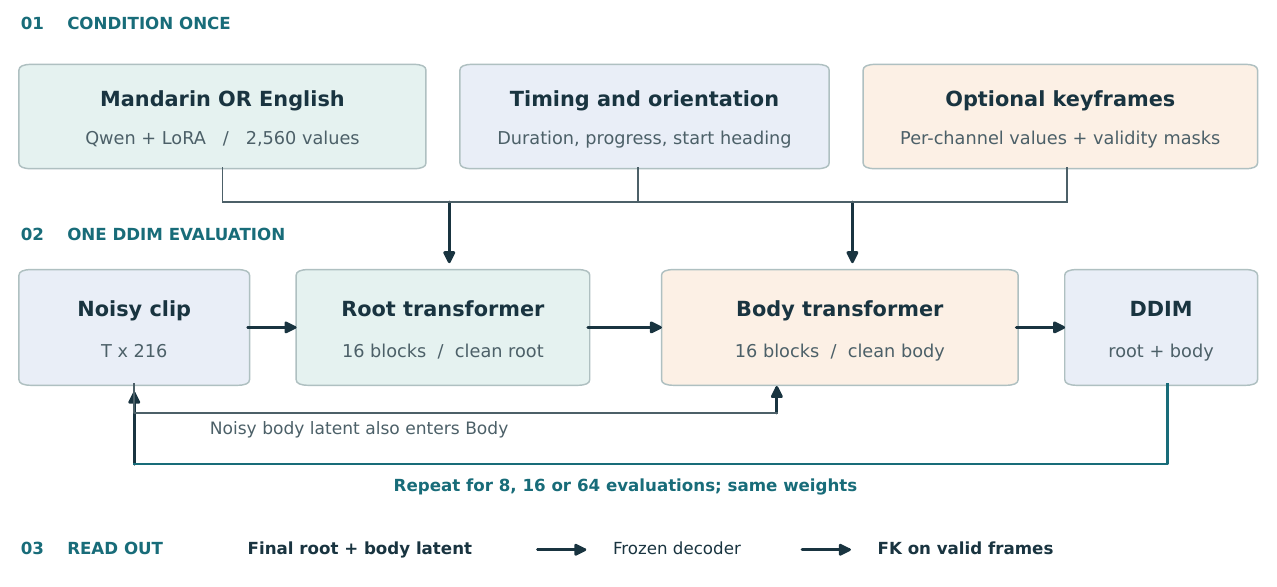}
\caption{Whole-clip inference. At each noise level the Root block sees the noisy root and body, while Body sees the noisy body and the dynamics of the clean root estimate. The DDIM update consumes \emph{both} clean estimates. Decode and FK occur at readout; display correction is optional and outside this loop.}\label{fig:method}
\end{figure}

\paragraph{What the legs know about the path.}
The arrow from Root to Body in Figure~\ref{fig:method} carries four values per frame. Write the clean physical root as $(p_x,p_y,p_z,c,s)$ and $\theta_i=\operatorname{atan2}(s_i,c_i)$. Before the fixed input scaling, the features are
\begin{equation}
 d_i=\left(20\,\operatorname{wrap}(\theta_i-\theta_{i-1}),\
            20\,\Delta p_{i,x},\ 20\,\Delta p_{i,z},\ p_{i,y}\right).
 \label{eq:dyn}
\end{equation}
Wrapping uses $\operatorname{atan2}(\sin\delta,\cos\delta)$, avoiding a spurious full turn across the angular branch cut. Translation is differenced in the current clip's X/Z coordinate system, not rotated separately into each frame's heading. With no prior root the first difference is zero. Four such vectors make 16 conditioning values per patch; these 16 values are not the 20 root values being generated. A planted leg can use this signal to offset pelvis travel, but is not guaranteed to do so.

We use deterministic DDIM updates at a subset of the 64 levels. The number of network evaluations is independent of the four-frame codec stride; Appendix~\ref{app:codec} gives the update and sampling grids.

\subsection{Kinematic controls and objective}
Known root components, world joint targets, and pose values are paired with validity masks. A masked value of zero is a valid target, not absence of a constraint. The control mix includes temporal bridges, endpoint poses, local and sparse joint conditions, and root paths. KV-Control adds geometric constraints as attention memory to a frozen masked generator~\cite{kvcontrol}. We instead expose values and masks to the denoiser during training, including updates with no text. We distinguish between condition inputs that the denoiser sees and optional output operations that subsequently enforce constraints. An output lock is not evidence of raw controllability.

The clean estimate receives masked regression in root and body latent space. Auxiliary terms supervise decoded rotations, FK, contact, joint velocity, root velocity and acceleration, heading velocity, and targets on specified entries. In abbreviated form,
\begin{equation}
\mathcal{L}=\mathcal{L}_{R}+\mathcal{L}_{B}+\sum_{k\in\mathcal{G}}\lambda_k\mathcal{L}_k
+\mathcal{L}_{\mathrm{aux}},
\label{eq:trainloss}
\end{equation}
where $\mathcal{G}$ contains the decoded and control objectives and $\mathcal{L}_{\mathrm{aux}}$ includes trajectory, wrist, support, and gait supervision. Decoding through a frozen codec supplies gradients to the denoiser without changing the latent contract. On trusted labeled support, absolute world-space foot speed and accumulated drift are more useful than a penalty that only asks the prediction not to slide more than a noisy reference. We also supervise relative swing and signed displacement so that simply taking smaller steps is not counted as a success. The selected checkpoint predates later exploratory contact-loss revisions; those revisions are excluded from our benchmark.

Appendix~\ref{app:codec} illustrates the masks and the loss terms associated with each representation.

\subsection{Physical data normalization}
We separate the actor's physical pelvis $p_i$ from the horizontal navigation reference $s_i$. In applicable 369-dimensional teacher records the physical displacement relative to the latter, $o_{i,\xz}$, is retained. For these records we use $p_{i,\xz}=s_{i,\xz}+o_{i,\xz}$ in forward kinematics. Already-correct sources are not corrected a second time, and lossy records with unrecoverable offsets are not described as repaired. Motion sampling and physical thresholds use a common frame rate and metres. For support auditing we pair contact labels with height and speed and check time continuity. This procedure is a consistency check over converted records, not proof of dynamic balance.

\begin{figure}[htbp]\centering
\includegraphics[width=\linewidth]{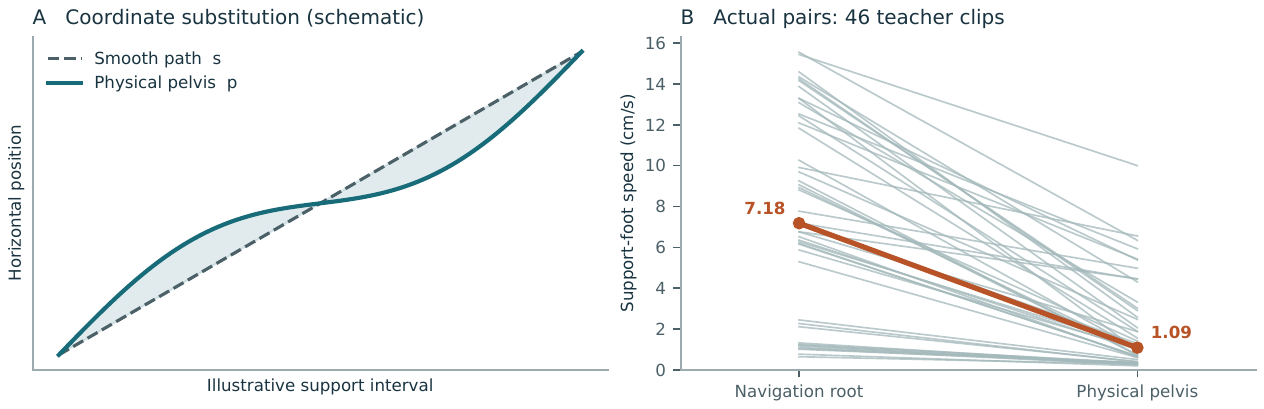}
\caption{Mechanism versus measurement. Left: illustrative one-dimensional paths, not measured coordinates. Right: each line is one paired teacher clip before and after restoring its physical pelvis, using the same rotations and contacts. The heavy line joins group medians (7.18 and 1.09\,cm/s). This is not the thresholded toe-pair percentage reported for free generation.}\label{fig:pelvis-audit}
\end{figure}

The conversion error admits a simple check. If $\ell_{i,h}$ is joint $h$'s rotated offset from the pelvis, replacing $p_i$ by $s_i$ changes \emph{every} joint's horizontal position by $-o_{i,\xz}$ under the same rotations. Its velocity error is therefore
\begin{equation}
 v^{\rm nav}_{i,h,\xz}-v^{\rm physical}_{i,h,\xz}
       =-20\,(o_{i,\xz}-o_{i-1,\xz}).
 \label{eq:pelvis-error}
\end{equation}
A constant offset shifts the skeleton but does not add sliding speed. A changing offset is the harmful case. Figure~\ref{fig:pelvis-audit} shows all 46 paired clips; this comparison needs neither a prompt nor a model prediction.

In 46 paired teacher clips, restoring the physical pelvis reduced median supporting-foot speed from 7.18 to 1.09\,cm/s with rotations and contact labels held fixed; all 46 improved. With the repaired root and decoded body the median was 2.26\,cm/s. This identifies an error upstream of learning. The same substitution is not available when generating from text alone.
\section{Training Data and Selection}
\label{sec:data}

The primary sampler draws from 872,864 training index rows and a separate 23,508-row validation pool. The training set includes 566,589 rows from Kimodo-derived teacher synthesis, 168,085 Seed/BABEL rows \cite{kimodo,babel}, 67,484 from HumanML3D \cite{humanml}, 39,331 from Motion-X \cite{motionx}, 18,906 SuSu rows \cite{susu,senti}, and 12,469 rows from four smaller teacher sources. These are window and caption records, not distinct people, unique animations, or extra motion-capture hours. Different sources may share motion families or source recordings; these counts do not establish absence of overlap with a public benchmark. The teacher and real-motion provenance is kept separate. Text readiness, contact plausibility, pelvis contract, and split assignment are checked before admission. Additional contrast and endpoint streams are tracked separately rather than counted again.

We train the codec before fitting the generator. Its frozen encoder defines the latent targets and its frozen decoder returns the joints on which geometric losses act. Figure~\ref{fig:stages} and Table~\ref{tab:trainalloc} give the training stages and final task allocation.
\subsection{Training the bilingual action encoder}
\label{sec:text-training}
Two instructions can name the same limbs and verbs yet request different
motions. Raising the left hand before a step is not the same as raising it
after the step. We train on groups that contrast two such meanings, rather
than treating every other sentence in a batch as an equally useful negative.
The 40,000 training groups cover order (14,000), left/right binding (8,000),
concurrence (6,000), repetition (6,000), and contact binding (6,000). Each
meaning has alternative English and Mandarin wordings. These are text
groups, not additional motion recordings.

We continue a prior semantic adapter (parent update 16,200) on frozen
Qwen3-Embedding-4B~\cite{qwen} with a fresh optimizer and sampler. Low-rank
updates~\cite{lora} are restricted to the query, key, value and output
projections of the upper twelve layers (indices 24--35). Rank 16, LoRA
$\alpha=32$, and dropout 0.05 give 3,932,160 trainable parameters in 48
projections. The frozen base uses 4-bit NormalFloat (NF4)
weights~\cite{qlora} with FP16 computation. The final non-padding
token is pooled and normalized in FP32, giving one 2,560-dimensional vector.
The first-update gradient audit found nonzero adapter gradients and no
base gradients.

Let $z_i$ be a normalized instruction vector, $P_i$ its same-meaning
paraphrases other than itself, and $N_i$ the alternative-meaning examples in its
contrast group. The relation term is
\begin{equation*}
 \mathcal L_{\rm rel}=\frac{1}{B}\sum_{i=1}^{B}
 \frac{1}{|P_i||N_i|}\sum_{p\in P_i}\sum_{n\in N_i}
 \max\!\left(0,\;0.03-z_i^\top z_p+z_i^\top z_n\right).
\end{equation*}
A pair of comparisons that clears the margin exerts no further pressure.
The update also includes labeled general sentence pairs, penalties for changing
embedding geometry, and replay of motion captions and Wikipedia text against
cached reference vectors. We use AdamW (peak $10^{-6}$, weight decay 0.01),
200 warm-up updates, subsequent 20,000-update learning-rate half-life,
gradient clipping at 1, and two relation microbatches per update. Development
checks take place every 500 updates. At the deployed update 20,000 the sampler
had visited all 40,000 groups but only 320,000 of the 640,000 available
surface entries. The run was paused at update 24,260, not at the deployed
adapter. Figure~\ref{fig:trainingrecord} shows this continuation from its own
warm start; Table~\ref{tab:bilingual-probe} instead compares the deployed
adapter with a different encoder.

\subsection{Training the motion generator}
\label{sec:motion-training}
The text encoder and the 640,000-update motion codec stay fixed. A training
record contributes at most one language view, never two embeddings
concatenated as one cue. We bucket whole 20\,Hz clips of 20--300 valid
frames by length and pad to a multiple of four. Each block supplies 20
explicit root values and a 196-dimensional target from the matched codec.
For each clip, 80\% of the time we draw the corruption level uniformly
from $1,\ldots,64$ and 20\% from $56,\ldots,64$. The probability of
drawing a level in the top nine is therefore $0.8(9/64)+0.2=31.25\%$. This
changes how often the model sees each level, whereas Min-SNR changes the
loss weight assigned to a level~\cite{minsnr}. This gives the learner
examples near the noisy starting state without paying for a complete DDIM
rollout on every item. The two 16-layer branches predict the clean block;
the decoded motion is also scored against rotations, world joints, contact
and temporal targets (Eq.~\ref{eq:trainloss}). Padded frames, and pairs
or triples spanning padding, do not contribute to the respective frame losses.

The final continuation inherits the generator, Adam moments and EMA from
global update 1,597,648; the cosine starts at the inherited rate with no new
warm-up. Each shuffled cycle of 100 updates contains 45 text-only updates,
40 with both text and controls, and 15 with controls only
(Table~\ref{tab:trainalloc}). Bridge batches expose short runs of poses on one
or both sides of a gap; endpoint batches read explicitly annotated records
(39,284 approved training rows, separate from the main sampler).
For bridge and endpoint batches at levels $\leq52$, a seam term compares
first and second differences of joint-position error at known/unknown
boundaries, with the committed pose held fixed. Its weight is 0.25, with
half weight on the second difference. This penalizes a velocity jump without
requiring a moving foot or pelvis to stop at a pin.

The checkpoint rule combines fixed denoising total, $0.2$ times the
constraint-goal loss and a stratified generation penalty. The latter checks
ten cues at three seeds rather than ranking solely by one-step denoising
error. The reported EMA is 61,352 optimizer updates beyond the continuation
boundary; 1,659,000 is its inherited global counter. Neither this stage nor
the text-adapter stage backpropagates through the other. The design
contribution is the pairing of motion-specific language contrasts and a
mask-aware, physically supervised generator; the experiments below measure
the two interfaces separately and do not attribute an end-to-end gain to
either ingredient in isolation.

\FloatBarrier
\section{Main Results}\label{sec:main-results}
We test three claims in turn: whether a generated take executes a direction, what changes when the director pins a pose, and what it costs to deliver the clip. The first two tests use the primary generator; the handset uses a separate export of the same architecture. We do not combine scores across those weights.

\subsection{Following a direction: comparison with ARDY and Kimodo}\label{sec:diversity}
We give all three systems the same 12 English directions and eight seed identifiers per direction. Each returns a five-second clip without pose pins or display correction. PocketTAKE and Kimodo use 16 denoising steps; ARDY uses four or ten evaluations per 40-frame horizon. A \emph{cue pass} checks one specified component of the instruction, not the entire performance. \emph{Skate} is the fraction of near-ground toe pairs moving above 20\,cm/s; \emph{seed spread} is the mean angular difference between limb poses from different seeds for the same direction. Larger spread is not necessarily better. These are development prompts, not a held-out human preference test. Appendix~\ref{app:panel} gives the prompt selection, skeletal alignment, filters and timing protocol.
\begin{table}[!hbp]\centering\small
\begin{tabular}{@{}lrrrrrrr@{}}\toprule
& \multicolumn{3}{c}{Cue and grounding} & \multicolumn{3}{c}{Angular variation (deg.)} & \\
\cmidrule(lr){2-4}\cmidrule(lr){5-7}
Model & Cue / 96 & Skate & Coverage & Seed & Prompt & Excursion & ID / 96 \\
\midrule
PocketTAKE 16 & 73 & 9.8\% & 88.4\% & 9.0 & 20.1 & 18.3 & 88 \\
ARDY 10 & 64 & 10.9\% & 90.5\% & 13.3 & 23.0 & 25.0 & 68 \\
ARDY 4 & 64 & 11.1\% & 94.2\% & 9.4 & 22.6 & 18.5 & 86 \\
Kimodo 16 & 68 & 8.8\% & 89.1\% & 9.3 & 19.9 & 17.6 & 82 \\
\bottomrule\end{tabular}
\caption{Raw five-second clips: 12 English directions, eight seeds each. Higher cue counts indicate more passes of the specified movement check. Lower skate indicates fewer fast-moving toe pairs among those near the ground; coverage is the fraction eligible on each native skeleton at 20 Hz. Seed and prompt spread and within-clip excursion are descriptive angles, not scores to maximize. ID counts correct leave-one-seed-out prompt assignments.}\label{tab:spread}\end{table}

\begin{figure}[tb]\centering
\includegraphics[width=.95\linewidth]{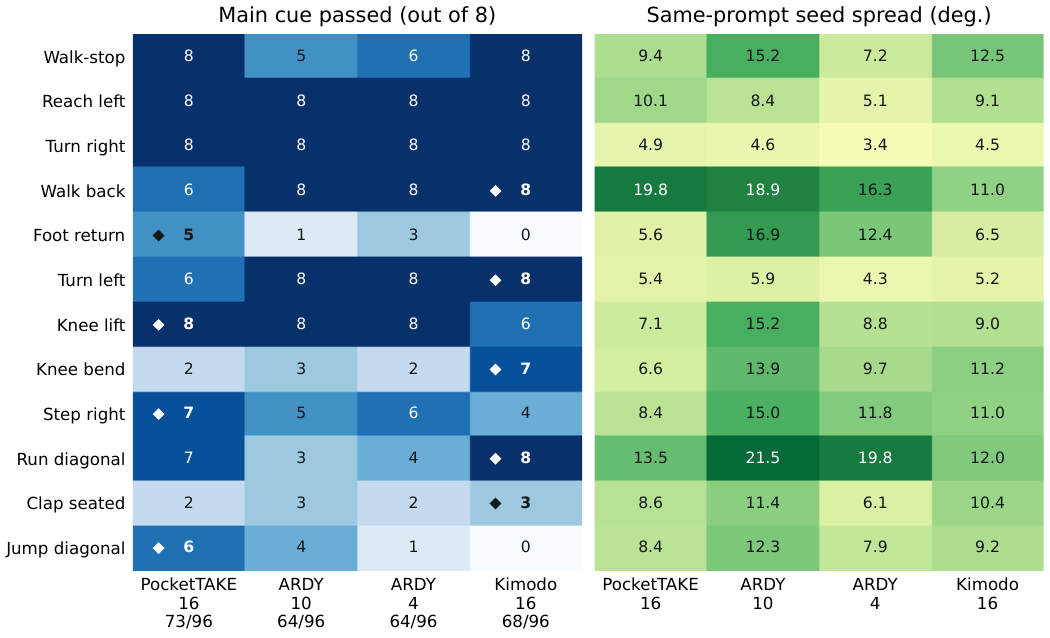}
\caption{All 12 English development instructions, eight seeds per setting. PocketTAKE uses the EMA at update 1,659,000. Left: seeds passing the prespecified cue, with totals below each column. A diamond marks the higher count between PocketTAKE and Kimodo; ties are unmarked. Right: mean angular distance between motions for the same instruction. Variation is not cue success: PocketTAKE's seated claps vary by $8.6^\circ$, yet only two of eight pass the wrist check.}\label{fig:div-panel}
\end{figure}

\paragraph{Cue following.}
Table~\ref{tab:spread} gives the aggregate result: 73/96 cue passes for PocketTAKE, 64/96 for either ARDY setting and 68/96 for Kimodo. Against Kimodo, PocketTAKE passes more seeds on four instructions: foot return (5/8 versus 0/8), knee lift (8/8 versus 6/8), step right (7/8 versus 4/8) and diagonal jumping (6/8 versus 0/8). It ties on three and passes fewer on the other five: knee bending (2/8 versus 7/8), walking back (6/8 versus 8/8), turning left (6/8 versus 8/8), diagonal running (7/8 versus 8/8) and seated clapping (2/8 versus 3/8). Figure~\ref{fig:div-panel} shows every prompt, including these misses.

\paragraph{Variation among valid takes.}
The stationary left-hand reach separates execution from variety. All eight clips per setting pass both the cue and the default ground/slide checks. Across those same seeds, limb-direction spread is $10.1^\circ$ for PocketTAKE, $8.4^\circ$ for ARDY~10, $5.1^\circ$ for ARDY~4, and $9.1^\circ$ for Kimodo. This is not simply farther reaching: median peak left-wrist forward excursion relative to the shoulder and initial pose is 36.3, 40.7, 41.9 and 41.3\,cm, respectively. This example was examined after scoring. Only five or six prompts per baseline comparison retain valid seed pairs at the default slide threshold; Appendix~\ref{app:panel} reports the denominators and threshold sensitivity.

\paragraph{Cost of returning the full clip.}
Table~\ref{tab:divtime} times the delivery of a complete five-second clip: 335\,ms for PocketTAKE (median), versus 523\,ms for ARDY~10, 213\,ms for ARDY~4 and 486\,ms for Kimodo. Its 616\,MiB motion-path peak is about 31\% below either ARDY setting and 46\% below Kimodo. Excluding text, PocketTAKE uses 109.6M denoiser plus 45.4M codec parameters (155.0M); the ARDY-Core40 model card reports approximately 192M total, of which 36M are the tokenizer. The saving is in the denoiser, not a smaller codec. Unlike PocketTAKE, ARDY need not wait for all five seconds: an isolated first two-second horizon takes 183\,ms at 10 steps or 79\,ms at four. The motion runtimes report PyTorch 2.6.0 (PocketTAKE), 2.7.1 (ARDY), and 2.5.1 (Kimodo in this panel); these are deployment measurements, not isolated architectural effects.
\begin{table}[!htbp]\centering\small
\begin{tabular}{lrrr}\toprule
Model & Full P50 / P95 (ms) & 40-frame P50 (ms) & Peak MiB \\
\midrule
PocketTAKE 16 & \textbf{335} / 341 & -- & \textbf{616} \\
ARDY 10 & 523 / 537 & 183 & 889 \\
ARDY 4 & 213 / 219 & 79 & 889 \\
Kimodo 16 & 486 / 488 & -- & 1139 \\
\bottomrule\end{tabular}
\caption{Different delivery contracts on the same RTX 3060. Full latency includes sampling and FK for five seconds, not text encoding. Only ARDY returns a playable two-second horizon, timed separately from an empty history (12 calls after three warmups). Memory is peak allocated by PyTorch. Bold identifies PocketTAKE, not column minima.}\label{tab:divtime}\end{table}

% Insert immediately after \input{desktop-delivery-table} in diversity-results.tex.
% New, paired fresh-text timing study only. The motion checkpoint in this table
% is the 1,659,000-update EMA used for the cached-text desktop timings.
\begin{table}[!htbp]
\centering\small
\setlength{\tabcolsep}{5pt}
\begin{tabular}{@{}llrr@{}}
\toprule
Text encoder & Motion model & Full P50 / P95 (ms) & Peak MiB \\
\midrule
Qwen + LoRA & PocketTAKE 16 & \textbf{471} / \textbf{480} & \textbf{3,195} \\
LLM2Vec & ARDY 10 & 666 / 681 & 5,749 \\
LLM2Vec & ARDY 4 & 380 / 388 & 5,749 \\
LLM2Vec & Kimodo 16 & 661 / 672 & 6,002 \\
\bottomrule
\end{tabular}
\caption{Fresh text to five seconds of world-space body joints on one RTX 3060.
Each row uses the same shuffled set of 12 English prompts and eight seeds per
prompt (96 batch-one calls after three warmups). We time each request from
tokenization through forward kinematics with CUDA synchronization and bind
all runs to the same four CPU cores local to the GPU.
Peak memory is the maximum allocation tracked by PyTorch with both models
resident. Bold marks PocketTAKE, not column minima.}
\label{tab:fresh-delivery}
\end{table}

\paragraph{What changes when the prompt is new?}
Table~\ref{tab:fresh-delivery} repeats the motion settings of
Table~\ref{tab:divtime} with no embedding cache, using the same
1,659,000-update PocketTAKE checkpoint as the desktop timing test. We use Qwen3-Embedding-4B
with its trained LoRA for PocketTAKE and Llama-3-8B-Instruct with both
LLM2Vec adapters for ARDY and Kimodo. Both text backbones use NF4-quantized linear layers~\cite{qlora} with FP16 computation; the motion networks remain in FP32. Model loading,
finger completion and foot locking are excluded.
PocketTAKE uses \textbf{44\% less peak memory} than ARDY and
\textbf{47\% less} than Kimodo. Its median latency is \textbf{29\% lower} than that of both
ARDY~10 and Kimodo~16. ARDY~4 is faster (380 vs.\ 471\,ms) but requires
2,554\,MiB more peak memory.
These are comparisons of deployed pipelines, not isolated effects of
the text encoder or the denoiser.

\FloatBarrier
\FloatBarrier
\subsection{What fixes a pose, and what directs the movement between poses?}
\label{sec:controls}
An animator might say \emph{raise both hands overhead, then lower them}, supply two poses with the arms down, or do both. The poses specify where to start and finish. They do not say what the hands should do in between. We test these inputs separately on the same generator, rather than comparing a text demo from one checkpoint with a transition demo from another.

\begin{figure}[htbp]\centering
\includegraphics[width=.98\linewidth]{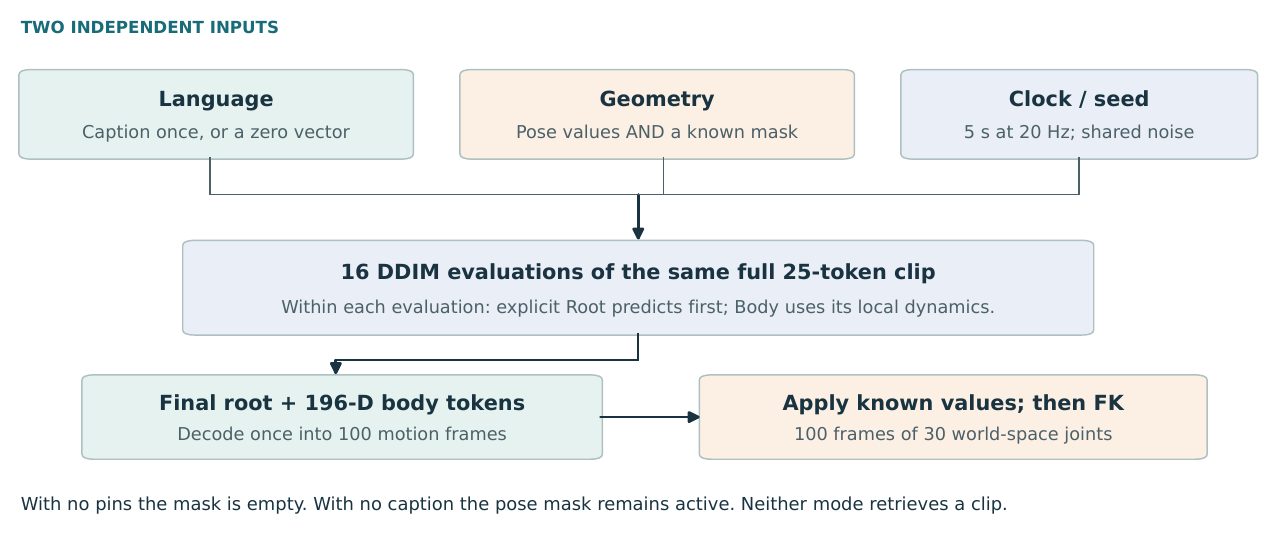}
\caption{Two independent controls, one sampler. A missing caption does not erase pose inputs. A missing pose is a false mask entry, not a target at the world origin. The denoising loop processes all 25 tokens together.}\label{fig:controlroute}
\end{figure}

\paragraph{From a cue to a returned take.}
For a caption $s$, the frozen text route supplies a single vector $q(s)\in\mathbb R^{2560}$. For this no-caption test we pass an all-zero vector of that shape, not the embedding of an empty sentence. Independently, let $M$ be a binary mask over frames and motion channels, and $A$ the corresponding known values. Text alone uses $M=0$; poses alone use $q=0$ and a nonempty $M$. With shared initial noise $\epsilon$, a duration of five seconds and the same DDIM budget, the worked example is
\begin{equation}
 (\epsilon,q,M,M\odot A)
 \ \xrightarrow{\;\mathrm{DDIM16}\;}\ 
 [\,\widehat R_{25\times20},\,\widehat B_{25\times196}\,]
 \ \xrightarrow{\;\mathrm{decode,\ project,\ FK}\;}\ 
 X_{100\times30\times3}.
 \label{eq:controlroute}
\end{equation}
Figure~\ref{fig:controlroute} traces Equation~\ref{eq:controlroute} for fixed duration and valid-frame masks. Four frame-level roots share a token with one body latent; the decoder runs once after denoising. The zero-based timestamps are $0,0.05,\ldots,4.95$ seconds. A known root can already affect denoising and is clamped before the decoder. The final pose projection is distinct from optional foot locking or IK; neither display operation is used here.

\paragraph{Paired intervention.}
We use three Mandarin prompts (squat/pause/stand, walk/stop, overhead stretch) and three fixed seeds. Each prompt has a separate, independently seeded take from the primary generator that donates example poses; it is \emph{not} motion capture, a teacher target, or a canonical performance of the caption. For each test seed we switch only the caption and the supplied frames: neither input, text only, endpoints only, text plus endpoints, or text plus frames 0, 50 and 99. A supplied frame fixes the five root values and 30 six-dimensional rotations, not the four contact channels. The unsupplied reference frames are available only to the evaluator. All 45 calls use the same primary checkpoint (1,659,000), frozen codec, FP32, CFG~1 and DDIM16. With neither input the same seed gives identical motion across all three prompt labels; those are repeated controls, not independent performances.

\begin{figure}[htbp]\centering
\includegraphics[width=\linewidth,height=.76\textheight,keepaspectratio]{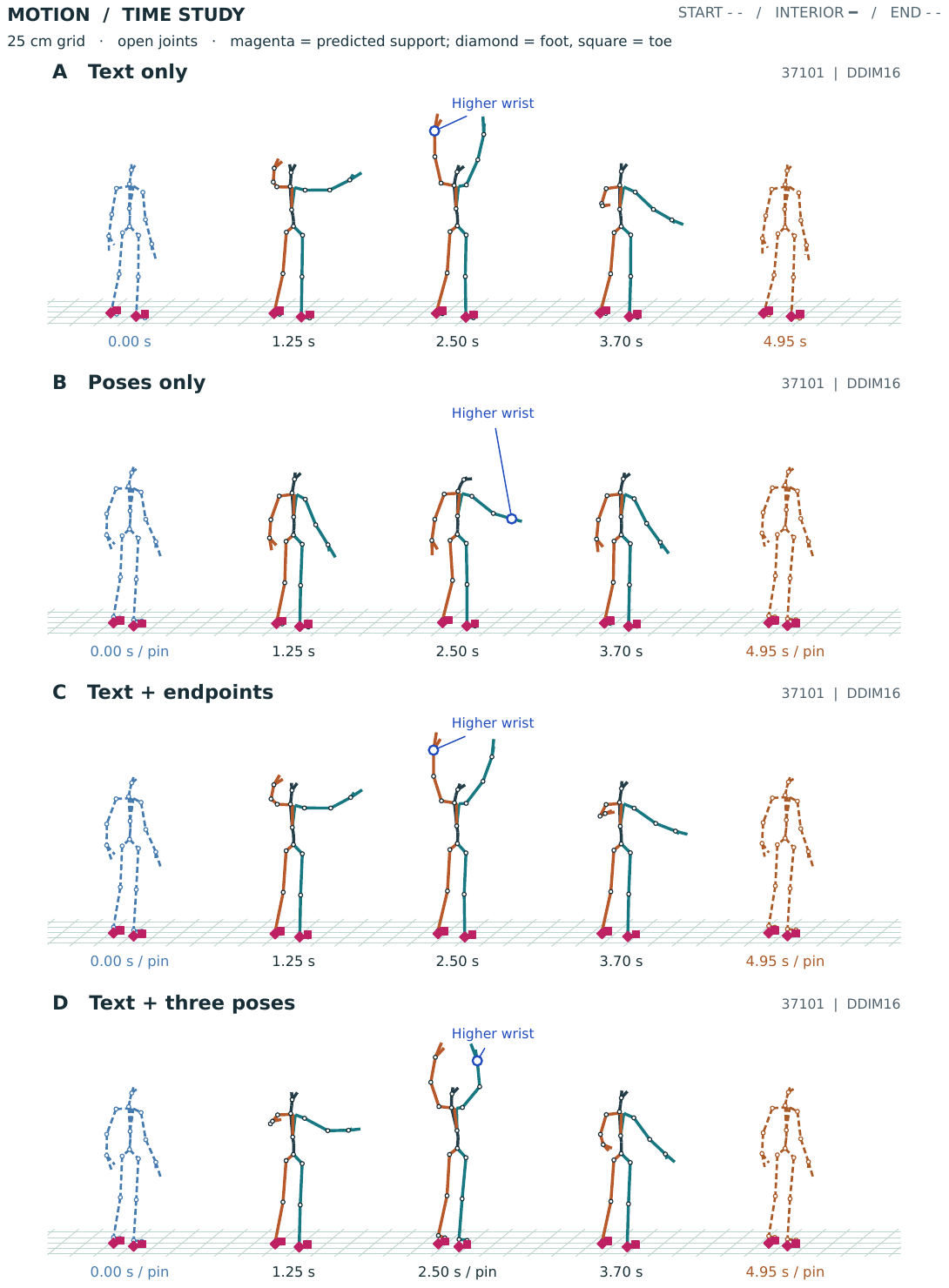}
\caption{Same overhead-stretch instruction and seed 37101. Dashed endpoints denote time, not a supplied constraint. Only timestamps marked as pins were fixed to the donor; the solid middle can therefore be generated freely or fixed. The blue circle identifies the higher wrist at the midpoint. Open joint nodes, the 25\,cm grid and the foot/toe support symbols follow Figure~\ref{fig:compoundzh}. Poses are spaced by time; measurements use unshifted world joints.}\label{fig:controlposes}
\end{figure}

\paragraph{Exact hit versus a useful transition.}
We measure world-joint distance to the independently drawn control source $X^*$, not accuracy against a unique correct motion. For the endpoints $K=\{0,99\}$ we take the worst joint and frame. For the interior we compare the same 97 frames $U=\{0,\ldots,99\}\setminus\{0,50,99\}$ in every mode:
\begin{equation}
 e_K=\max_{t\in K,j}\|X_{tj}-X^*_{tj}\|_2,\qquad
 d_U=\frac{1}{30|U|}\sum_{t\in U,j}\|X_{tj}-X^*_{tj}\|_2 .
 \label{eq:controlmetrics}
\end{equation}
Table~\ref{tab:controlpaired} also gives mean joint distance at frame 50. We test an instruction-specific criterion: is \emph{either} wrist above the head at any instant in the take? It checks one observable part of the stretch cue, not timing, aesthetics or the subsequent lowering.

\begin{table}[htbp]\centering\small
\caption{Nine prompt--seed comparisons per row; distances and speeds are medians of per-take statistics. Endpoint columns distinguish the decoded motion immediately before final pose projection from the returned motion. The first two rows have no requested pose: their distances only measure disagreement with another take. Boundary speed is the largest joint speed on either endpoint-adjacent frame pair, not a smoothness pass/fail score. The last column counts only the three stretch seeds.}\label{tab:controlpaired}
\begin{tabular}{lrrrrrr}\toprule
& \multicolumn{2}{c}{$e_K$ (cm)} & Mid & $d_U$ & Boundary & A wrist\\
Input & Before & Returned & (cm) & (cm) & (m/s) & above head\\\midrule
No text or poses & 67.21 & 67.21 & 31.70 & 38.73 & 0.06 & 0/3 \\
Text only & 65.50 & 65.50 & 21.87 & 33.05 & 0.08 & 3/3 \\
Poses only & 7.44 & 0.00 & 35.19 & 25.08 & 0.26 & 0/3 \\
Text + endpoints & 6.11 & 0.00 & 31.86 & 20.60 & 0.28 & 3/3 \\
Text + three poses & 5.25 & 0.00 & 0.00 & 13.73 & 0.25 & 3/3 \\
\bottomrule

\end{tabular}
\end{table}

With the same endpoints and no caption, none of the three takes lift a wrist above the head; with the caption, all three do. Text alone gives three of three. Adding the independently chosen overhead middle pose gives three of three as well, but that outcome is directly specified, not evidence of better language understanding. Endpoint poses are exact after projection in all pinned modes; before it, the median worst-joint error is still 6.11\,cm with text and endpoints. An exact endpoint is therefore a property of the returned interface, not proof that the unconstrained decoder landed there.

\begin{figure}[htbp]\centering
\includegraphics[width=\linewidth]{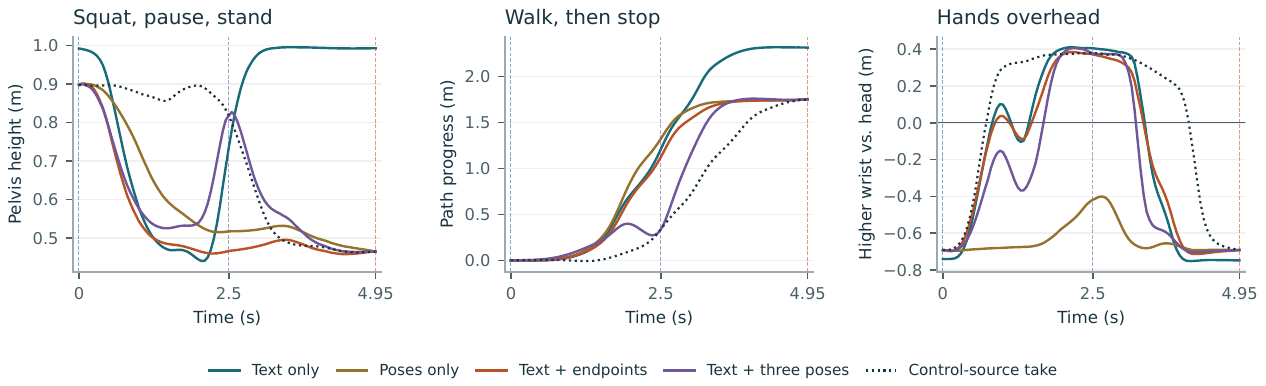}
\caption{What the pose strip cannot show: timing, world travel and conflicts. Same first seed in all panels. Left: pelvis height. Middle: pelvis progress along the control source's start-to-end direction. Right: height of the higher wrist relative to the head (a wrist clears the head only above zero). The dotted curve is the independent take that supplies poses. Vertical guides identify candidate pin times; only the masks specified for each curve are active.}\label{fig:controltraces}
\end{figure}

The squat in Figure~\ref{fig:controltraces} exposes a conflict: the source ends crouched, although the text says to stand. Text alone returns to standing in the illustrated seed; supplying that crouched final pose forces the opposite ending. The walking example exposes a different ambiguity: paths reach the same endpoint but start and stop at different times. Thus matching particular poses, following a sentence and reproducing timing are three distinct claims. This small, selected-input experiment isolates the interface; it does not estimate an overall language-following rate or establish naturalness for arbitrary user-authored poses.
\FloatBarrier

\subsection{From a new Mandarin instruction to a take on a phone}\label{sec:delivery}
A cached text vector measures the cost to repeat a direction; it omits the cost of giving a new one. We measured both on a OnePlus 10 Pro (Snapdragon 8 Gen 1, 12\,GB RAM). From a new Mandarin sentence the phone runs quantized Qwen and its LoRA adapter, samples and decodes 100 body frames, and conditions the released HandPrior~\cite{handprior} on that body to produce synchronized fingers. Only the hand network runs on Hexagon; the body and text run on the CPU. There is no server call.

\begin{figure}[htbp]\centering
\includegraphics[width=.94\linewidth]{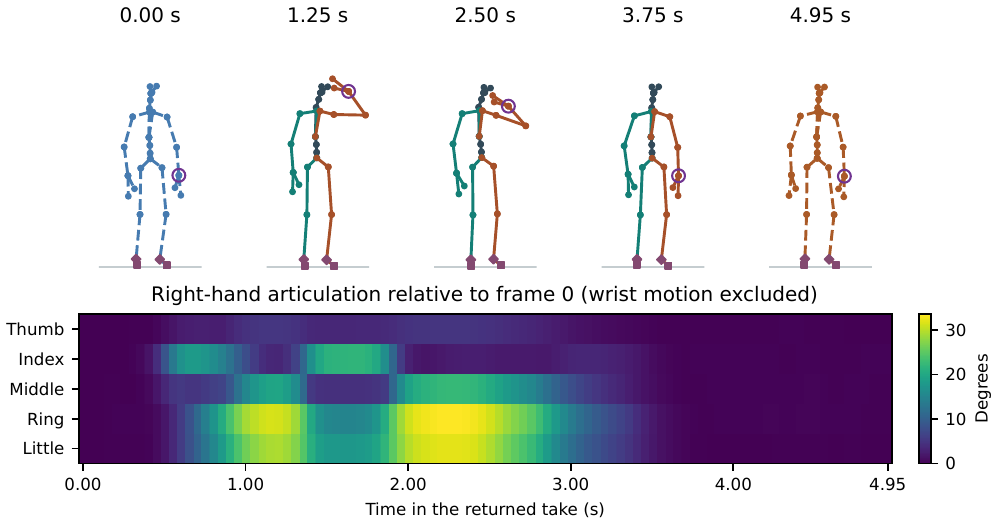}
\caption{Actual OnePlus output for the Mandarin right-hand wave (dashed first and last poses, solid intermediate frames), cached
FP32 DDIM16. Top: poses in one fixed world view; the circle identifies the
right wrist, heel/toe markers indicate predicted contacts (filled above
0.5). Bottom: each row is one digit's mean local angular change across
its three joints, relative to frame zero. Wrist rotation alone cannot
change these values. The plot describes this take, not gesture
recognition or grasp quality.}\label{fig:phonehands}
\end{figure}

\begin{table}[htbp]\centering\small
\begin{tabular}{@{}lrrrr@{}}\toprule
& \multicolumn{2}{c}{Warm latency (s)} & \multicolumn{2}{c}{Peak RSS (MiB)}\\
\cmidrule(lr){2-3}\cmidrule(l){4-5}
Input on handset & DDIM8 & DDIM16 & DDIM8 & DDIM16\\\midrule
New Mandarin sentence & \textbf{2.421} & 4.036 & 5,011 & 5,414\\
Cached Mandarin vector & \textbf{0.498} & 1.561 & 454 & 873\\
No text or pose input & 0.592 & 1.575 & 454 & 874\\\bottomrule
\end{tabular}
\caption{Five-second body-and-finger generation on the OnePlus 10 Pro, with only the hand network on Hexagon. Steps refer to the body sampler. For each input mode and budget, latency is the median of 18 warm requests across two processes; memory is the largest process resident-set high-water mark recorded in those requests, rounded to the nearest MiB. Loading and rendering are outside the latency measurement.}\label{tab:delivery}
\end{table}
Initialization plus the first eight-step request with new Mandarin took 9.36--9.87\,s. Beating the playback duration after warm-up is not the same as starting playback immediately. Figure~\ref{fig:phonehands} shows what the hand stage adds: the individual fingers rotate relative to their parents rather than simply following the wrist. Its CPU fidelity setting is separate from the faster setting timed in Table~\ref{tab:delivery}.
The desktop comparison and the phone test answer different questions. In the 12-cue panel the primary generator occupied 616\,MiB of GPU memory on the motion path, excluding the text encoder (Table~\ref{tab:divtime}); this is not the memory needed for a fresh sentence. The appendix reports body-only quantization (Table~\ref{tab:mobile}), the paired hand-accelerator comparison (Table~\ref{tab:phonehtp}), and the numerical cost of reducing hand-network evaluations (Table~\ref{tab:handbudget}).

\section{Analysis: Language, Motion and Sampling}
The main comparison tests delivered motions. We now isolate what the language encoder distinguishes, which parts of compound instructions survive generation, whether consecutive takes join smoothly, and how much grounding changes with the sampling budget.
\subsection{Does the text encoder preserve bilingual action relations?}
\label{sec:bilingual-probe}
An action cue can contain familiar words but express the wrong relation: reaching
\emph{while} stepping is different from reaching \emph{after} stepping. We
compare our deployed 2,560-dimensional Qwen3-Embedding-4B + LoRA encoder
(adapter update 20,000) with the 4,096-dimensional LLM2Vec reference route~\cite{llm2vec}.
We score both encoders directly in each language, without translation. The
comparison is between the deployed encoding recipes (NF4 Qwen base, FP16
compute; Q8 LLM2Vec with its two adapters), not a precision-controlled
ablation of LoRA in isolation.

The paired development probe contains 500 groups: 100 each for concurrency,
contact binding, laterality, repetition, and temporal order. Each group
contains two competing meanings with three query paraphrases per meaning per
language. For each query, cosine similarity to the canonical description of
the correct meaning must exceed that to the alternative by $10^{-6}$.
Reusing the queries against English and Mandarin candidates yields 3,000
decisions per direction, not 12,000 independent instructions. We matched
all 12,000 decision identifiers before scoring. Accuracy weights groups and
meanings equally; the stricter measure requires all three paraphrases of a
meaning to succeed.

\begin{table}[htbp]\centering\small
\begin{tabular}{lrrrrr}
\toprule
&\multicolumn{2}{c}{Accuracy (\%)} & Paired gain [95\% CI]
&\multicolumn{2}{c}{All paraphrases (\%)}\\
Query $\to$ candidate & LLM2Vec & Ours & (percentage points) & LLM2Vec & Ours\\
\midrule
English $\to$ English &73.93&85.30&$+11.37$ [10.03, 12.67]&39.3&61.2\\
English $\to$ Mandarin &55.97&84.43&$+28.47$ [27.00, 29.90]&40.5&61.5\\
Mandarin $\to$ English &55.67&97.07&$+41.40$ [40.20, 42.53]&45.1&92.0\\
Mandarin $\to$ Mandarin &74.63&98.07&$+23.43$ [22.23, 24.67]&42.2&94.5\\
\bottomrule
\end{tabular}
\caption{Matched action-relation decisions on the development probe. Intervals
are percentiles of 10,000 paired group bootstraps stratified by relation;
they describe variation within this probe, not checkpoint-selection uncertainty.}
\label{tab:bilingual-probe}
\end{table}

\begin{figure}[htbp]\centering
\includegraphics[width=\linewidth]{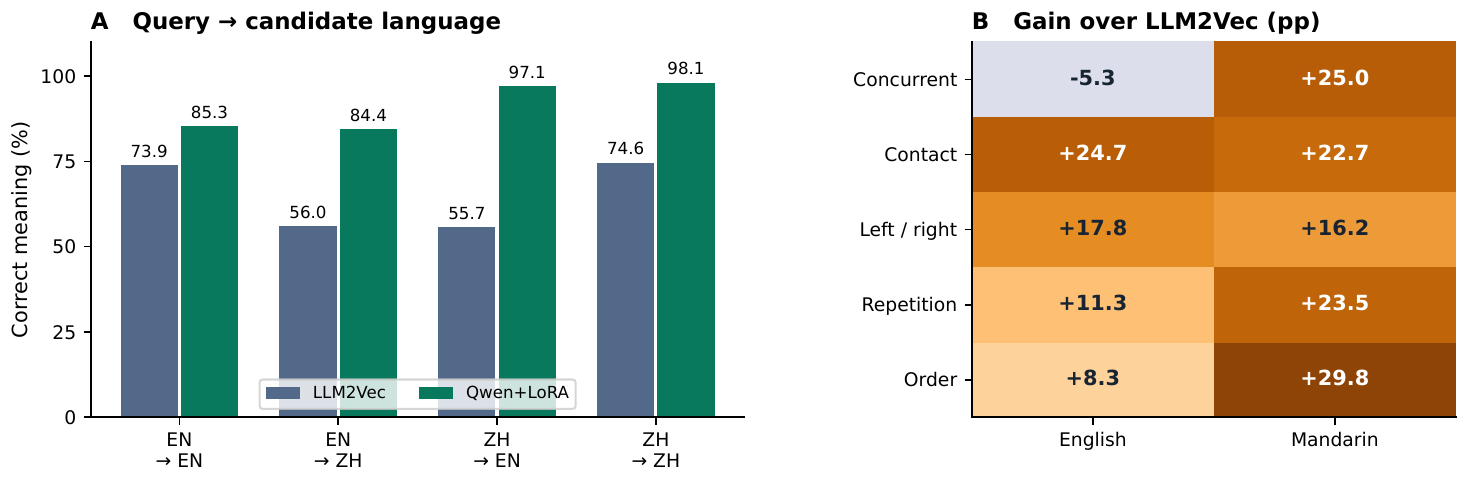}
\caption{Text-only action-relation discrimination. Left: both encoders on the
same queries and candidate languages. Right: same-language accuracy gains
by relation; negative values favor LLM2Vec.}
\label{fig:bilingual-probe}
\end{figure}

The largest gain is for Mandarin queries against English candidates
(Table~\ref{tab:bilingual-probe}). For Mandarin temporal order, accuracy rises
from 70.0\% to 99.8\%. One important counterexample is English concurrency:
77.5\% for LLM2Vec versus 72.2\% for ours (Figure~\ref{fig:bilingual-probe}).
The probe was used for adapter selection; the sealed test was not opened.
These results support bilingual discrimination in the \emph{text condition},
not a claim that the generated body follows every relation, or that the
encoder alone improves gait, grounding, or timing.

\subsection{Can a take follow a sequence of directions?}
A cue can ask two body parts to act together or one action to follow another. SINC studies simultaneous actions across body parts~\cite{sinc}, while Event-T2M represents a complex instruction as a sequence of events~\cite{eventt2m}. We test what survives when the entire instruction is encoded as one vector. We tested ten Mandarin compound directions, each with six seeds, using the primary weights at DDIM64 without pose pins, retrieval or foot locking. Twelve of the 60 takes passed the specified partial movement checks, covering five cue families. Passing does not certify the whole sentence: bringing a wrist near the head, for example, is not grasping a bottle.

\begin{figure}[htbp]\centering
\includegraphics[width=.98\linewidth,trim=0 349bp 0 0,clip]{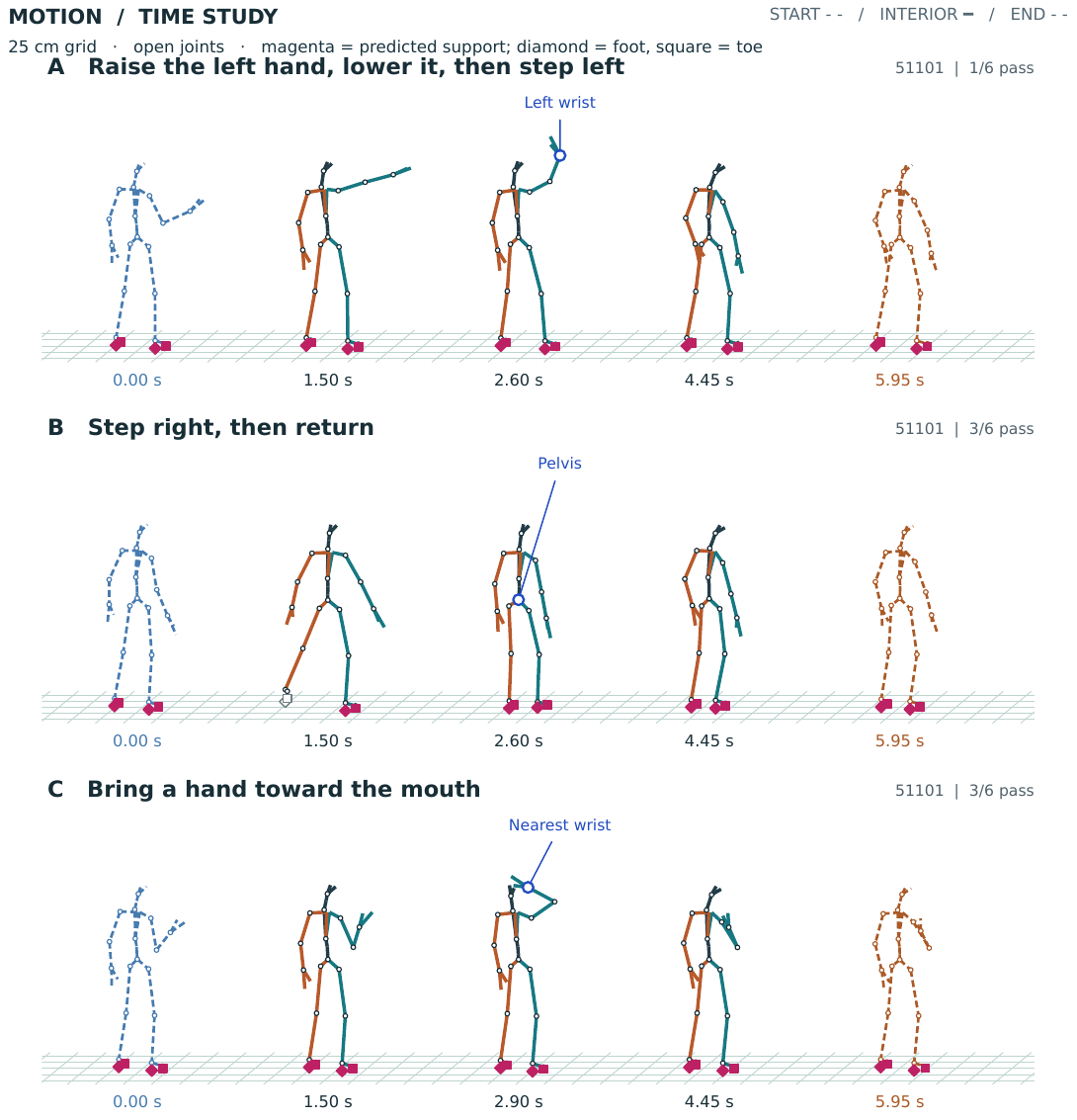}\par\smallskip
\includegraphics[width=.98\linewidth,trim=0 0 0 372bp,clip]{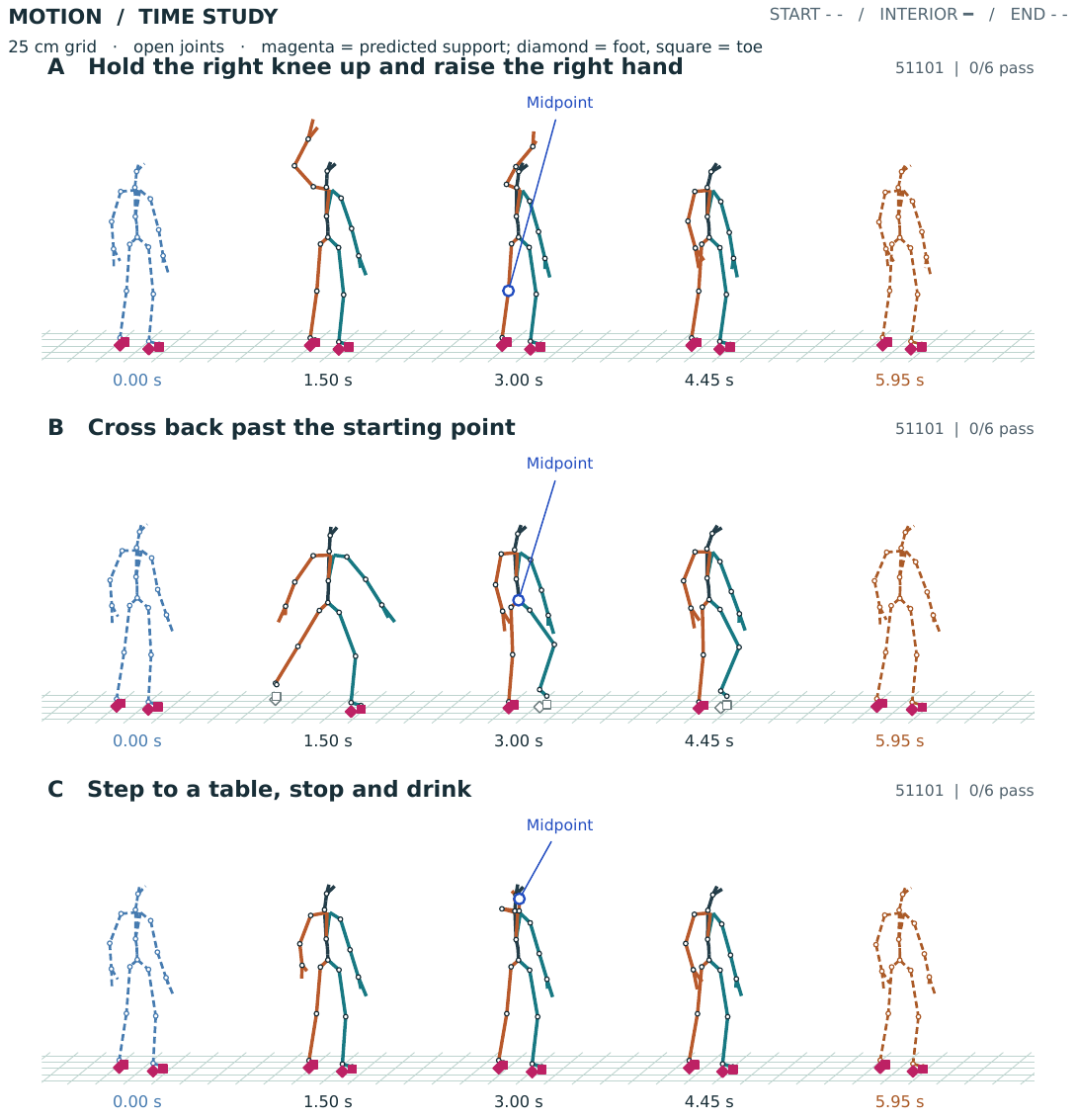}\par\smallskip
\includegraphics[width=.92\linewidth,trim=0 210bp 0 0,clip]{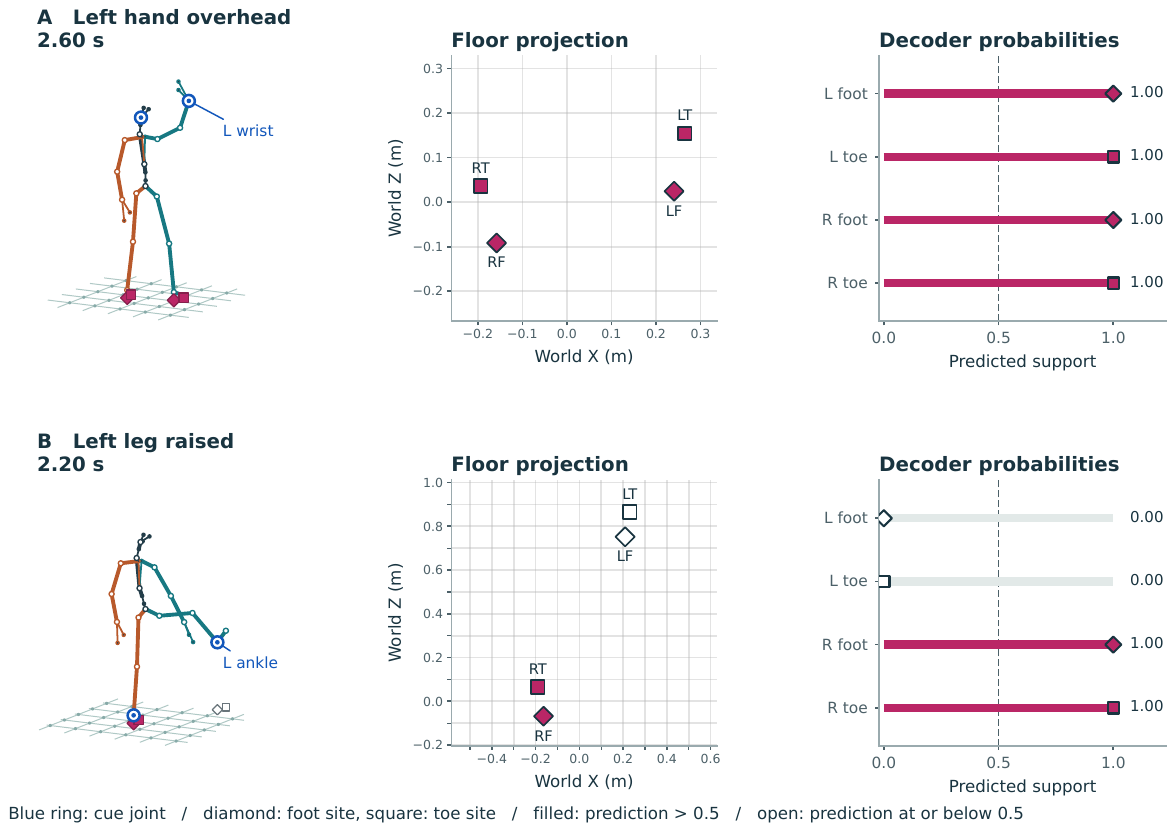}
\caption{Two directions, different outcomes. Top: the left wrist clears the head by 17\,cm, lowers, then the pelvis moves about 24\,cm left (one of six seeds passed). Middle: none of six passed the step-to-table, stop and drink check; we show the first seed. Dashed endpoints and solid interior poses are generated, not imposed. Poses are spaced by time, not travel. Bottom: the top take at 2.60\,s in world coordinates, with heel/toe sites and their four predicted support probabilities. Predicted contact alone does not establish a planted foot.}\label{fig:compoundcontrast}
\end{figure}
In Figure~\ref{fig:compoundcontrast} the successful take passed an explicit order check. Reversing that order in the instruction produced no passing takes. The lower panel also shows why poses alone cannot diagnose foot sliding: a foot can be close to the floor with high predicted contact while moving horizontally. The fixed-world overlays in Figure~\ref{fig:overlays} retain the horizontal travel that the time strips separate for legibility. Appendix~\ref{app:atlas} gives the full plates and selection rules.
\begin{figure}[htbp]\centering
\includegraphics[width=\linewidth]{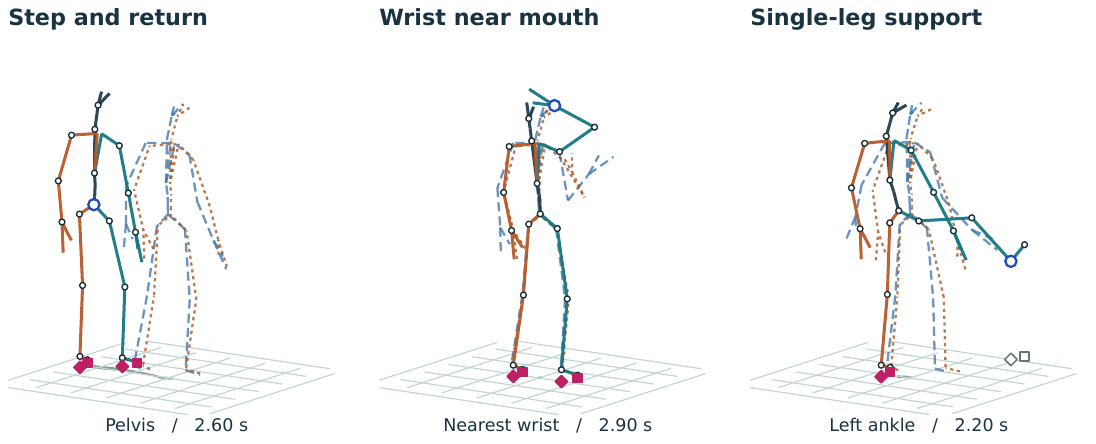}
\caption{Same-space exposure of three takes from the full plates in Appendix~\ref{app:atlas}. All poses share one fixed camera and planar origin within a take; neither yaw nor horizontal travel is removed. Blue long dashes: first frame; rust short dashes: final frame; solid limbs: the highlighted interior frame. Overlapping silhouettes really do coincide in projection. Floor marks and contact symbols refer to the solid frame.}\label{fig:overlays}
\end{figure}

\subsection{Can the next take start where the last one ends?}
In a separate desktop test (continuation checkpoint, update 1,575,000; DDIM16; no text), we chained forward travel, a left or right turn, and further travel. The next segment uses the previous final pose as its first-frame constraint: the local origin \emph{and yaw} are redefined at that frame, then the generated segment is transformed back to world coordinates. Across the two directions and three seeds (12 joins), the largest reported boundary pose mismatch was zero, by construction. The median root velocity jump across the joins was 0.356 m/s raw and 0.073 m/s after guarded display correction. Matching a pose does not match its derivative. Phone speed and desktop continuation were tested separately: we have not measured a handset producing a constrained next segment before its playback deadline.

\paragraph{Translation alone cannot join two takes.}
For a planar pelvis path $u_i$ expressed in the next local frame, let $H_*$ be the previous final heading rotation and $p_{*,\xz}$ the previous final position. The reconstructed path and a finite-difference continuity diagnostic are
\begin{equation}
 p^{\rm world}_{i,\xz}=p_{*,\xz}+H_*u_i,\qquad
 J_v=20\left\|(p_{b+1}-p_b)-(p_b-p_{b-1})\right\|_2 .
 \label{eq:join}
\end{equation}
Here $u_0=0$; the second expression uses the full world pelvis at shared frame $b$ and its neighbors. The heading at the boundary rotates the \emph{next displacement} as well as the initial pose. Figure~\ref{fig:chains} separates exact positional anchoring from speed discontinuity, which remains measurable even with a shared pose. DartControl conditions successive motion primitives on motion history~\cite{dartcontrol}. Our no-text test transfers a single pose without the preceding motion history.
\begin{figure}[htbp]\centering
\includegraphics[width=\linewidth]{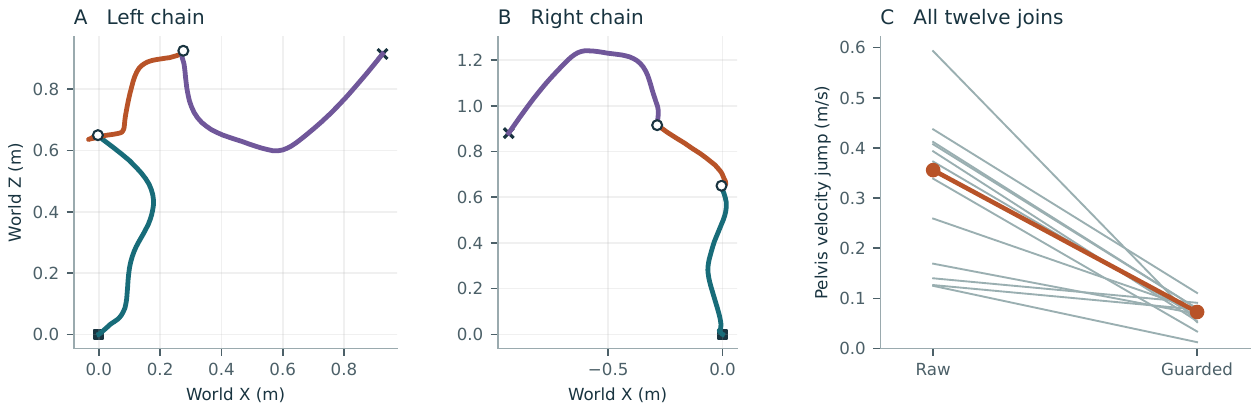}
\caption{Continuation checkpoint, no text, DDIM16. Raw pelvis paths for the same seed (21501): teal, rust and violet are the three consecutive takes; squares start the chain, circles are joins and crosses end it. World axes are not actor-relative left/right labels. At right each line is one join across both turn directions and all three seeds; heavy line connects medians from raw and guarded display output.}\label{fig:chains}
\end{figure}

\subsection{Sampling budget and support}
With the same generator and initial seeds, does increasing the number of denoising steps improve grounding? We test ten Mandarin directions with two seeds each, unit guidance and no pins or IK. The budget timings in Table~\ref{tab:budgets} use a Tesla V100 with cached language; the RTX 3060 comparisons use a separate panel. At 20\,Hz we pool adjacent toe-frame pairs with both endpoints below 5\,cm, then count the fraction moving faster than 20\,cm/s in 3D~\cite{kimodo}. Coverage is the fraction of all toe pairs eligible for that test. A clip can score well by staying still; the score is meaningful only alongside intended travel.
\begin{table}[t]
\centering\small
\caption{Fixed primary generator, 20 raw generations per budget. Warm latency is in milliseconds; memory is peak allocated MiB; coverage and skating are percentages. Sliding is reported for both 3D and horizontal toe speed. Smaller sliding rates are not evidence of better instruction following.}
\label{tab:budgets}
\begin{tabular}{lrrrrrr}
\toprule
Budget & p50 & p95 & Memory & Coverage & Skate 3D & Skate XZ \\
\midrule
DDIM8 & 195.1 & 211.9 & 616 & 96.44 & 19.72 & 17.78 \\
DDIM16 & 336.5 & 392.8 & 616 & 96.97 & 7.01 & 6.02 \\
DDIM64 & 1333.0 & 1471.1 & 616 & 95.18 & 6.82 & 5.70 \\
\bottomrule
\end{tabular}
\end{table}

Moving from 8 to 16 steps reduces pooled skating by 12.71 percentage points; going from 16 to 64 costs about four times as much for a further 0.19-point reduction. If each clip receives equal weight instead of each eligible pair, the 16- and 64-step rates are 7.39\% and 7.69\%, reversing their rank. Nor does display correction always help: applying it unconditionally raises the 16-step panel's 7.01\% raw rate to 8.28\%. We use 16 steps as a practical setting, not as an optimum for all actions. Appendix~\ref{app:diagnostics} gives the timing protocol, sensitivity to prompt composition and a matched-speed caveat for comparisons with Kimodo.

\FloatBarrier
\section{Discussion and Limitations}
The tests reveal two different failure modes. A pose can land exactly after projection while the movement leading to it is wrong. Likewise, a set of takes can vary across seeds while none executes the requested action. Knee bending and seated clapping remain difficult on the English panel, and concurrent actions still pass only a minority of the compound checks. Restoring the physical pelvis makes a teacher target more faithful; it cannot plant a generated foot when the model chooses a new trajectory.

The mobile result measures a warm, complete clip, not first-frame streaming, sustained thermal performance or on-device pose-constrained continuation. MotionEVA evaluates response to changing prompts by accounting for inference delay during playback~\cite{motioneva}. A full-clip timing does not measure that response. Nor do our small development panels measure perceived naturalness or establish bilingual generalization. A stronger test would export the primary weights, hold out source recordings and prompt families, and use the same seeds for meaning-matched English and Mandarin directions on desktop and handset. Blinded raters should score side, order and concurrence separately from naturalness.

\section{Conclusion}
PocketTAKE lets a director specify a motion with a sentence, a pose, or both. With the same endpoint poses and noise, adding a caption changed the gesture between the pins; it did not guarantee that the gesture was correct. The primary generator passed more cue checks than ARDY or Kimodo on the shared English panel and used less GPU memory for a complete clip with cached text. Separately, the mobile export returned five seconds of synchronized body and finger motion from a new Mandarin sentence in 2.421\,s on a warm handset. Taken together, the results support local delivery and complementary text and pose control, not a general lead in motion fidelity.

\paragraph{Availability.}
We will release inference code and checkpoints through the \href{https://github.com/ColddFlame/pockettakes}{PocketTAKE repository}; the project page is \url{https://colddflame.github.io/pockettakes/}. Evaluation notes and the release checklist are public. Third-party assets remain subject to their original terms. Appendix~\ref{app:scope} discusses remaining controls and future applications.

\begin{samepage}
\paragraph{Author information.}
Peidong He is a student in the School of Health Science and Engineering at the University of Shanghai for Science and Technology and Chief Technology Officer of LaplaceMate Limited. Tianjiao Gai is Chief Executive Officer and a researcher at LaplaceMate Limited. Hongliu Yu is the academic supervisor at the School and the corresponding author.\par
\end{samepage}

\FloatBarrier
\phantomsection\clearpage
\appendix

\section{Evaluation Weights and Reproducibility}\label{app:weights}
The main motion-quality and pose-control results use the generator's exponential moving average at update 1,659,000, the cumulative count of single-GPU training on a Tesla V100 followed by a single-GPU continuation run on an NVIDIA L40. The root and body transformers have 16 layers each; the denoiser has \MotionParams{} parameters. All sampling budgets use these same weights and the same frozen four-frame, 196-dimensional body codec (\CodecParams{} parameters; update 640,000). Parameter counts exclude the text encoder and its adapter.

For the primary generator we vary the number of DDIM evaluations (8, 16 or 64), keeping the solver, noise schedule, frame grid and cache precision fixed. The order of timed calls is shuffled in each pass; repeat timings do not create new quality samples.

\section{Codec, sampler and control interfaces}\label{app:codec}
\begin{figure}[htbp]\centering
\includegraphics[width=\linewidth]{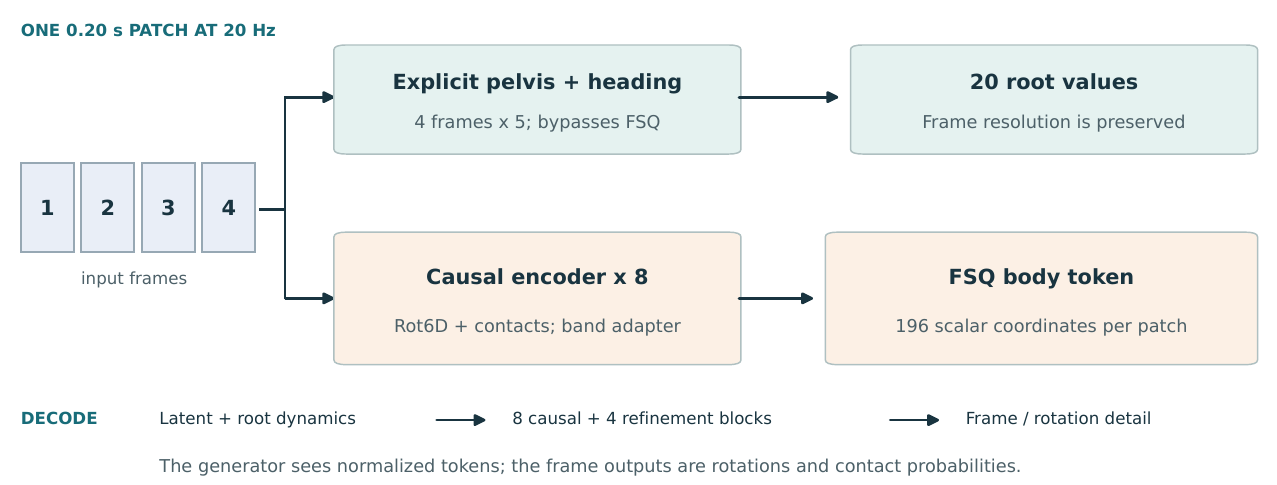}
\caption{The codec contract in Eq.~\eqref{eq:pack}. Temporal differences enter the body encoder through a residual adapter. Explicit root dynamics condition the decoder; a frame residual and gated rotation correction refine its outputs. Causality applies to the codec, not to the whole-clip denoiser.}\label{fig:codec}
\end{figure}

\paragraph{What survives a four-frame bottleneck?}
Figure~\ref{fig:codec} separates two objects with the same time index but different meanings. With $m_i$ the frame-valid bit, $u_i$ the 184 body/contact values and $I_j=\{4j,\dots,4j+3\}$, write the data contract as
\begin{equation}
 R_j=\operatorname{vec}(r_{I_j}),\qquad
 q_j=\operatorname{FSQ}\!\left(E_\phi(u_{\leq 4j+3},m_{\leq 4j+3})_j\right),
 \qquad B_j=\operatorname{Norm}_{\phi}(q_j).
 \label{eq:pack}
\end{equation}
The subscript denotes the $j$th causal encoder output, not independent encoding of each patch. Padding has its own validity mask. During denoiser training $B_j$ is a clean target. At inference there is no reference motion to encode: the sampled body estimate is denormalized and rounded back to the codec grid at decode. The real-valued root is never rounded to that grid. Table~\ref{tab:contract} gives a worked non-multiple-of-four example.
\begin{table}[htbp]\centering\small
\caption{Shape check for 101 requested frames at 20\,Hz (batch dimension omitted). This is an illustrative calculation, not another benchmark.}\label{tab:contract}
\begin{tabular}{lll}\toprule
At the interface & Size & What happens to the last patch?\\\midrule
Physical input & $101\times189$ & Pad to 104 frames; mask $[1,0,0,0]$.\\
Explicit root & $26\times20$ & Five of its 20 slots are valid.\\
Body latent & $26\times196$ & One valid frame keeps token 26 active.\\
Denoiser input & $26\times216$ & Root and body channel masks differ.\\
Returned world joints & $101\times30\times3$ & Drop the three padded frames.\\\bottomrule
\end{tabular}
\end{table}

At frame resolution the fast-detail head composes a bounded angular residual with the decoded rotation, rather than adding two rotation matrices:
\begin{equation}
 \widehat Q_{i,h}=Q^{\mathrm{base}}_{i,h}\exp([\delta_{i,h}]_\times).
 \label{eq:rotation}
\end{equation}
Here $h$ indexes a joint, $[\cdot]_\times$ is the skew matrix of a rotation vector, and $Q^{\mathrm{base}}$ is obtained after the frame correction and six-dimensional rotation conversion. This permits small angular changes without moving the explicit pelvis or overwriting every joint. It is a description of the module, not a claim of an isolated accuracy gain.

\begin{figure}[htbp]\centering
\includegraphics[width=\linewidth]{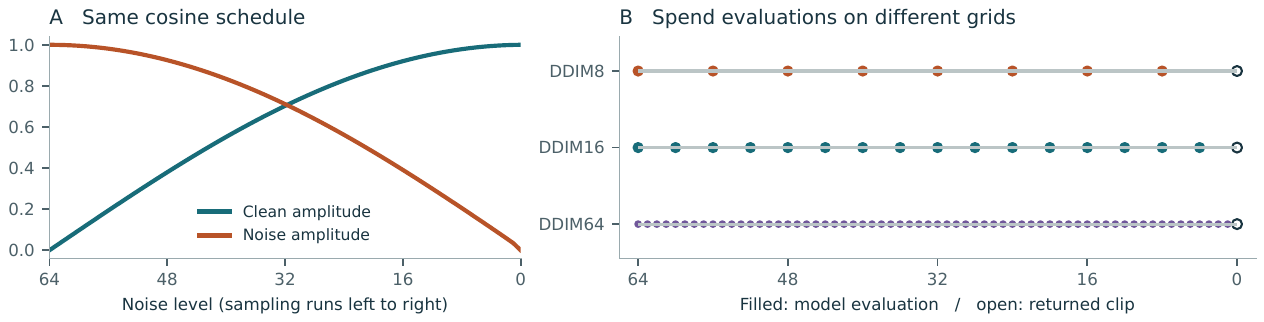}
\caption{Signal/noise amplitudes and nested sampling grids for Eq.~\eqref{eq:update}. The same primary-generator weights are used for every row of Table~\ref{tab:budgets}. The grids explain the compute difference, not on their own its effect on skating.}\label{fig:grid}
\end{figure}

\paragraph{One solver, several budgets.}
On valid, unconstrained channels let $a_k$ be the clean amplitude of the 64-level cosine schedule ($a_0=1$, $a_{64}=0$), $b_k=\sqrt{1-a_k^2}$ and $\widehat X_0=[\widehat R_0;\widehat B_0]$ in model coordinates. For $k>\ell$ a deterministic step is
\begin{equation}
 \widehat\epsilon_k=(X_k-a_k\widehat X_0)/b_k,\qquad
 X_\ell=a_\ell\widehat X_0+b_\ell\widehat\epsilon_k .
 \label{eq:update}
\end{equation}
All three grids start at $k=64$, where $a_{64}=0$ and the terminal signal-to-noise ratio is zero~\cite{terminalsnr}. The placement of intermediate evaluations can itself affect sampling~\cite{ays}. We use nested grids, not schedules optimized separately for each budget.
Figure~\ref{fig:grid} shows where the network is evaluated. With eight calls the last prediction is at level 8; with sixteen there is another at 4. The open circle at zero is the returned estimate, not another model call. This distinction also explains why a four-frame codec patch does not mean four denoising steps.

\paragraph{A known zero is not missing data.}
Let $V$ denote valid, unpadded slots; let $M$ select supplied root entries in the same normalized coordinates as $X$. A root clamp is
\begin{equation}
 \Pi_{M,V}(x;y)=V\odot\bigl[M\odot y+(1-M)\odot x\bigr].
 \label{eq:mask}
\end{equation}
For instance, $p_x=0$ with $M_x=1$ remains at zero after the update; with $M_x=0$ it may move. The sampler reimposes known root values around DDIM updates. A world-space wrist goal is different: it conditions the network and supervises decoded joint predictions. It is not a scalar coordinate of the 196-D latent that can simply be clamped in Eq.~\eqref{eq:mask}. A final spatial projection, when used, must be scored separately.
\begin{figure}[htbp]\centering
\includegraphics[width=.96\linewidth]{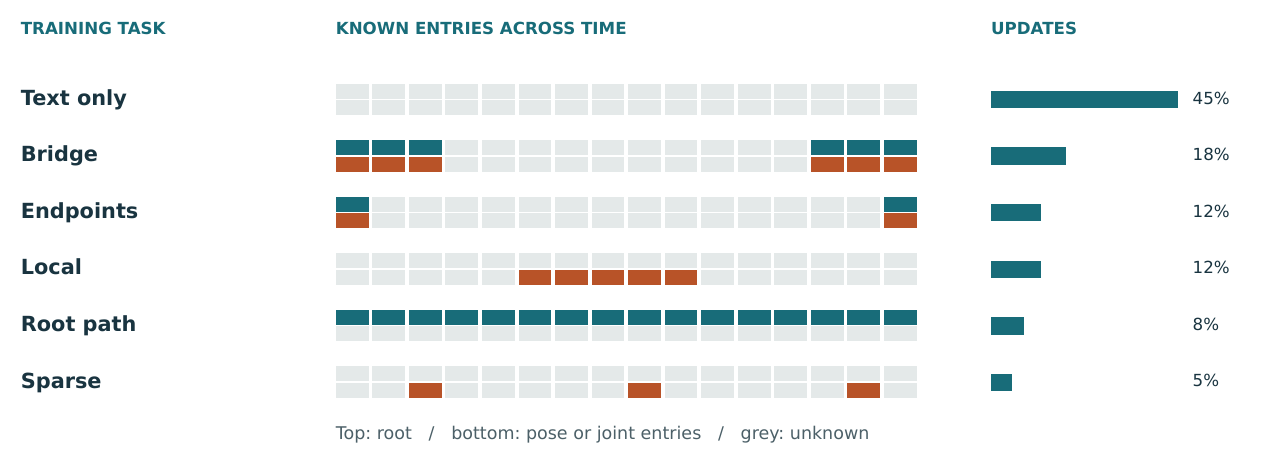}
\caption{Illustrative control patterns, paired with the actual primary-generator training mixture. Marks depict representative known times/channels, not literal masks from the loader or fixed lengths used by every training example. A bridge can expose context on both sides; endpoints expose poses at individual times. Text-only has no supplied kinematic entries.}\label{fig:masks}
\end{figure}

\begin{table}[htbp]\centering\small
\caption{Where supervision is applied in Eq.~\eqref{eq:trainloss}. A low error at one interface does not validate the next one.}\label{tab:loss-interfaces}
\smallskip
\begin{tabular}{@{}>{\raggedright\arraybackslash}p{.20\linewidth}>{\raggedright\arraybackslash}p{.355\linewidth}>{\raggedright\arraybackslash}p{.38\linewidth}@{}}\toprule
Interface & Quantity compared & Why the distinction matters\\\midrule
Hybrid tokens & Smooth L1 on unknown valid root entries and valid clean body tokens & A supplied root value should not earn prediction credit.\\
Decoded frames & Rotation, FK, contact logits and temporal differences on valid frames/pairs & A small latent error can still displace a wrist or toe.\\
Control targets & Specified pose channels and world-joint coordinates at masked times & A valid target of zero must not disappear.\\
Support and travel & Horizontal support speed and drift; gait and directional travel cues & An actor standing still can score well on foot speed alone.\\\bottomrule
\end{tabular}
\end{table}

\FloatBarrier
\FloatBarrier
\section{Training records and task exposure}
\label{app:training}
\begin{figure}[htbp]\centering
\includegraphics[width=\linewidth]{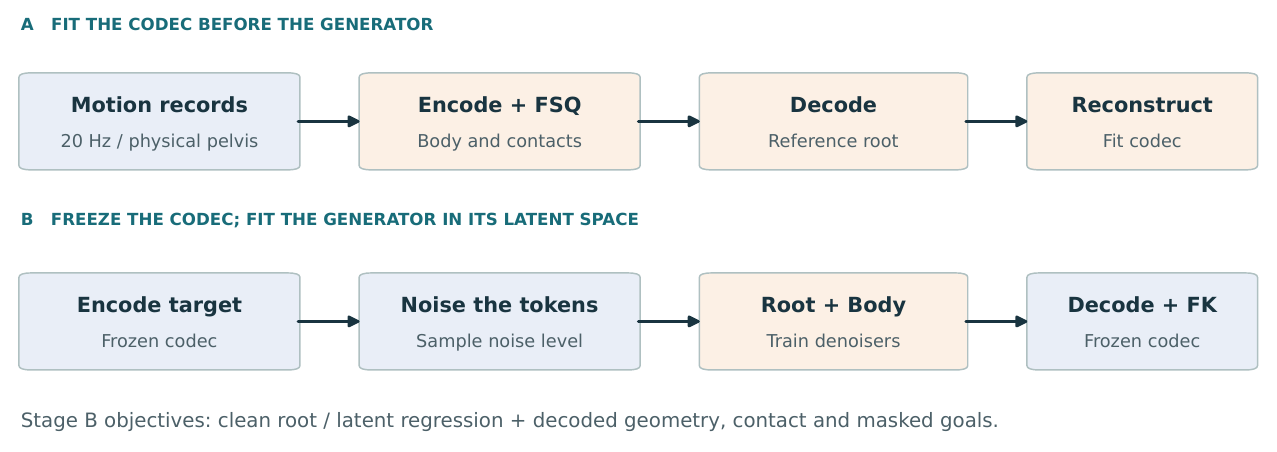}
\caption{Training is staged. First fit a codec to reference motion. Then use its frozen encoder to define the denoising target and its frozen decoder to evaluate generated geometry. Decoded losses can backpropagate through the decoder to generated inputs without updating decoder parameters. Deployment does not need a reference-motion encoder pass.}\label{fig:stages}
\end{figure}
\begin{figure}[htbp]\centering
\includegraphics[width=.96\linewidth]{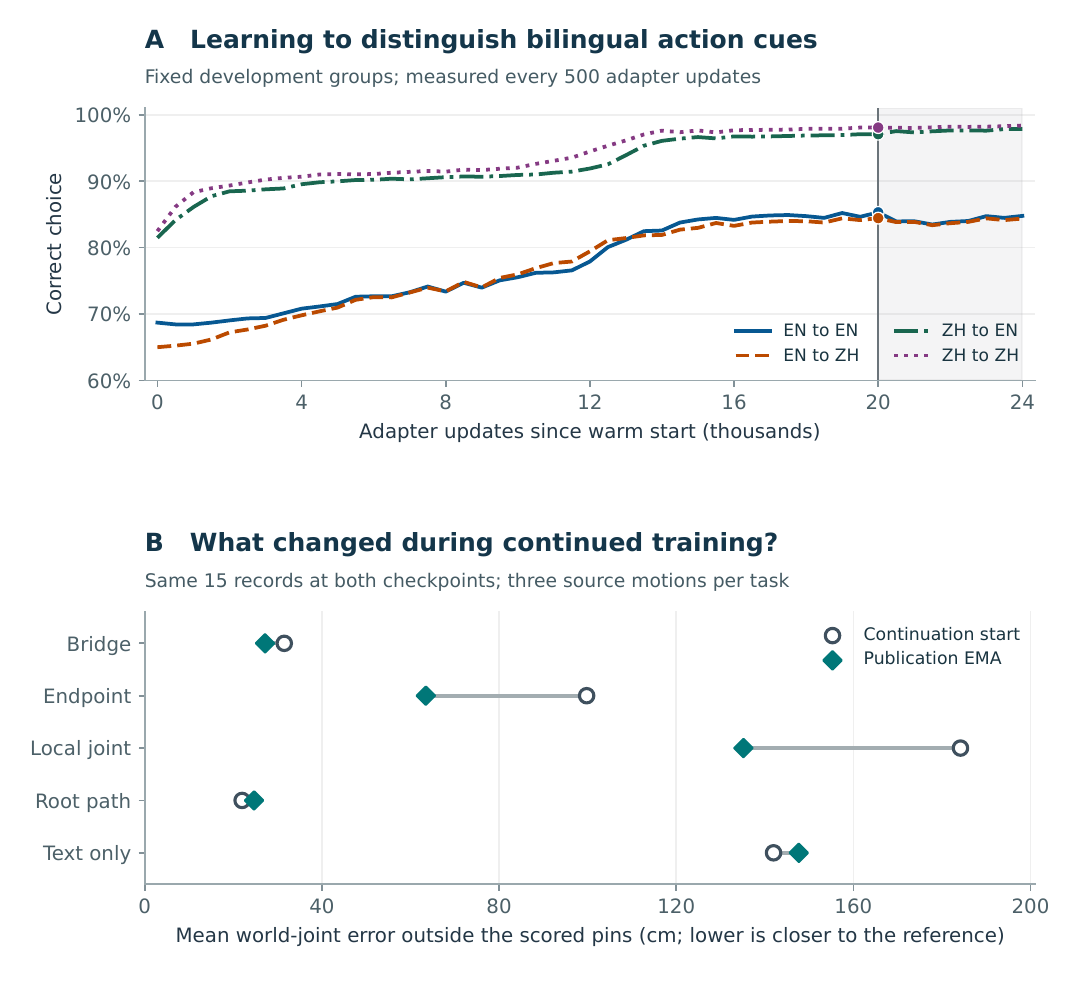}
\caption{Two training records with different denominators. (A) Action-relation
choice accuracy by query and candidate language (3,000 decisions/direction);
markers at 20k denote the deployed adapter. Shading shows later, non-deployed
evaluations. (B) Fixed-seed DDIM16 generations without final pose projection,
paired by record, task and text presence at global updates 1,597,648 and
1,659,000. The error is relative to one reference motion, not a text-adherence
score. Only the two measured checkpoints are connected; no intervening
learning curve is implied.}
\label{fig:trainingrecord}
\end{figure}
The adapter, codec and generator use separate update counters. The text
trace in Figure~\ref{fig:trainingrecord} starts from an already trained
adapter, not from untuned Qwen or from LLM2Vec. The 500 development groups
were reused during selection: the curve measures development progress,
not held-out test accuracy. At the warm start and the deployed checkpoint,
English-to-Mandarin accuracy was 65.00\% and 84.43\%, respectively;
Mandarin-to-Mandarin was 82.47\% and 98.07\%.

\begin{table}[htbp]\centering\small
\begin{tabular}{lrrl}
\toprule
Update type & With text & No text & What the learner sees\\
\midrule
Text only &45&0&No geometric pins\\
Bridge &13&5&Short prefix, suffix, or both; optional middle segment\\
Endpoint &8&4&Explicit first, last, or paired endpoint record\\
Local joint &9&3&Timed hand/foot positions or orientations\\
Root path &6&2&Planar path and heading over a span\\
Sparse &4&1&Scattered pose, root or contact entries\\
\midrule
Total &85&15&100 optimizer updates per shuffled cycle\\
\bottomrule
\end{tabular}
\caption{Task exposure in the final primary-generator training stage. These are update
counts, not corpus proportions. Single-device AdamW, batch 64, one microbatch
per update; inherited learning rate $1.065\times10^{-6}$, cosine floor
$4.8\times10^{-7}$. All inference budgets use the same selected EMA.}
\label{tab:trainalloc}
\end{table}

For the motion comparison we matched all 27 condition rows from the same
15 validation records. Each controlled task uses three records twice
(with and without text); the three text-only records each appear once.
Bridge, endpoint and local-joint errors decrease; path and text-only
errors increase. The endpoint mean drops from 99.8 to 63.5\,cm, while the
text-only mean rises from 142.0 to 147.7\,cm. These are world-space
distances on entries outside the scored joint pins, so errors in root travel
can dominate. They must not be equated with the much smaller fixed-noise
denoising FK errors. The probe has no sparse-only group, and continuation
changed more than one objective: the comparison does not isolate the seam
loss, prove better language following, or establish a gain for every task.

\FloatBarrier
\section{Extended motion atlas}\label{app:atlas}
\subsection{Compound actions: reading the order, travel and support}
\label{sec:compound}
We generated 60 new six-second takes from ten Mandarin cues and six common seeds (51101--51106). Inputs were cached Qwen+LoRA captions from the separate compound-gesture and presenter-gesture caption files, not reference motions. We used the same primary checkpoint at DDIM64 and CFG~1, with no pose pins, retrieval, foot locking or IK. This is a qualitative selection from development families, not an independent test of generalization.

\begin{figure}[p]\centering
\includegraphics[width=\linewidth]{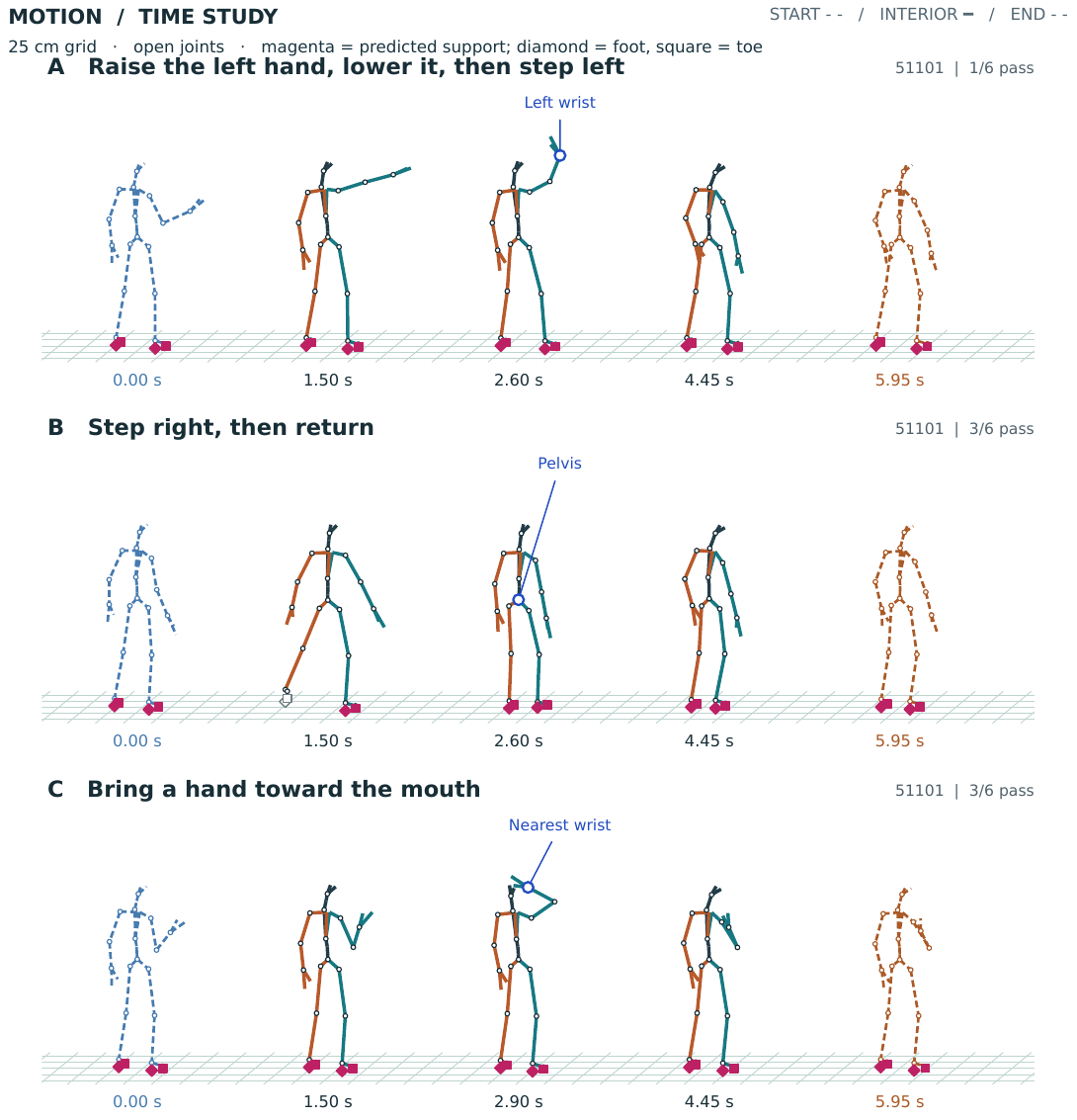}
\caption{Selected staged gestures. Measurements use world coordinates; pelvis-centred poses are spaced by time for legibility. \textbf{A:} The left wrist rises 17\,cm above the head, lowers, then the character moves about 24\,cm left. \textbf{B:} The pelvis moves right and returns to within 2\,cm of its starting point. \textbf{C:} On the stationary drinking cue, the nearer wrist approaches to 24\,cm from the head and ends 44\,cm away. This is an approach-and-lower gesture; there is no bottle, hand-object contact or liquid simulation. Dashed blue and rust depict generated start and end poses. Solid poses are actual interior frames; the leader marks the measured extremum. Circles are FK joints; blue rings highlight the joints used in the cue measurement. Teal is left and rust is right. The floor lattice is fixed at 25\,cm intervals. Diamonds mark foot sites, squares mark toes; magenta fill denotes an active predicted channel and white fill an inactive one.}
\label{fig:compoundzh}
\end{figure}
\FloatBarrier

\begin{figure}[!htbp]\centering
\includegraphics[width=\linewidth]{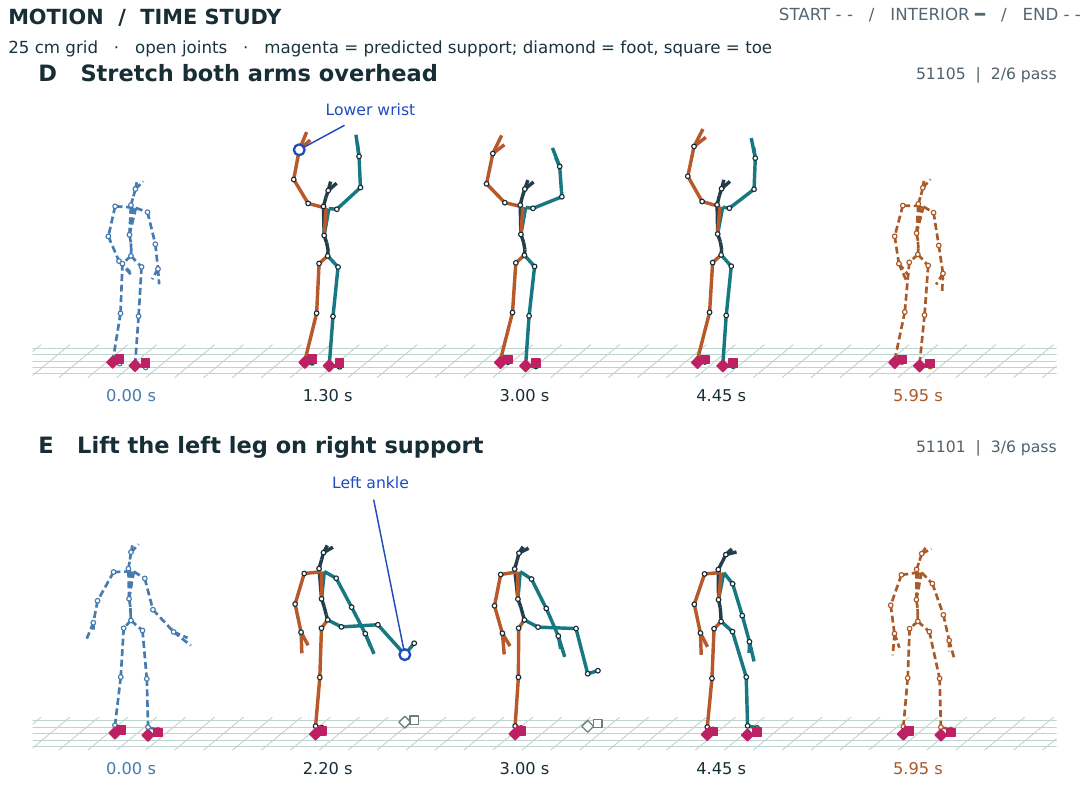}
\caption{Selected articulated gestures with the same camera and contact legend. \textbf{D:} Both arms rise and lower; the lower of the two wrists clears the head by more than 30\,cm. \textbf{E:} While the pelvis stays within 2\,cm of its starting point at the end, the left ankle peaks 53\,cm above the right and comes back down. That test captures the lift and return, not the requested looseness of the leg shake. Both rows report the raw decoder contact probabilities thresholded at 0.5, not measured forces or evidence of a non-sliding foot. The floor grid is a visualization aid, not an environment input.}
\label{fig:compoundsupport}
\end{figure}

\paragraph{Which takes qualify?}
Figures~\ref{fig:compoundzh} and~\ref{fig:compoundsupport} show one take for \emph{every} cue family with a qualifying sample. For example, in row A the left wrist must clear the head, fall below it, and only then may the pelvis move left. We rank eligible takes by the near-floor skating fraction (Eq.~\ref{eq:skatemeasure}), requiring at least 24 eligible toe-frame pairs, and break ties by seed. Twelve of 60 takes meet their cue checks, covering five of the ten cues. Each row reports the result for all six seeds, not just the illustrated take.

\FloatBarrier

\paragraph{What do the checks establish?}
In row C, the pelvis must stay within 12\,cm of its start, a wrist must come within 32\,cm of the head, and the wrist must subsequently end at least 15\,cm farther away. This does not measure where fingertips would meet a bottle. Conversely, reaching an endpoint does not establish the requested intermediate order: among six seeds, only one completed the lift--lower--move test in row A. We retain all candidates and cue decisions in the experiment record.

\begin{figure}[!htbp]\centering
\includegraphics[width=.98\linewidth]{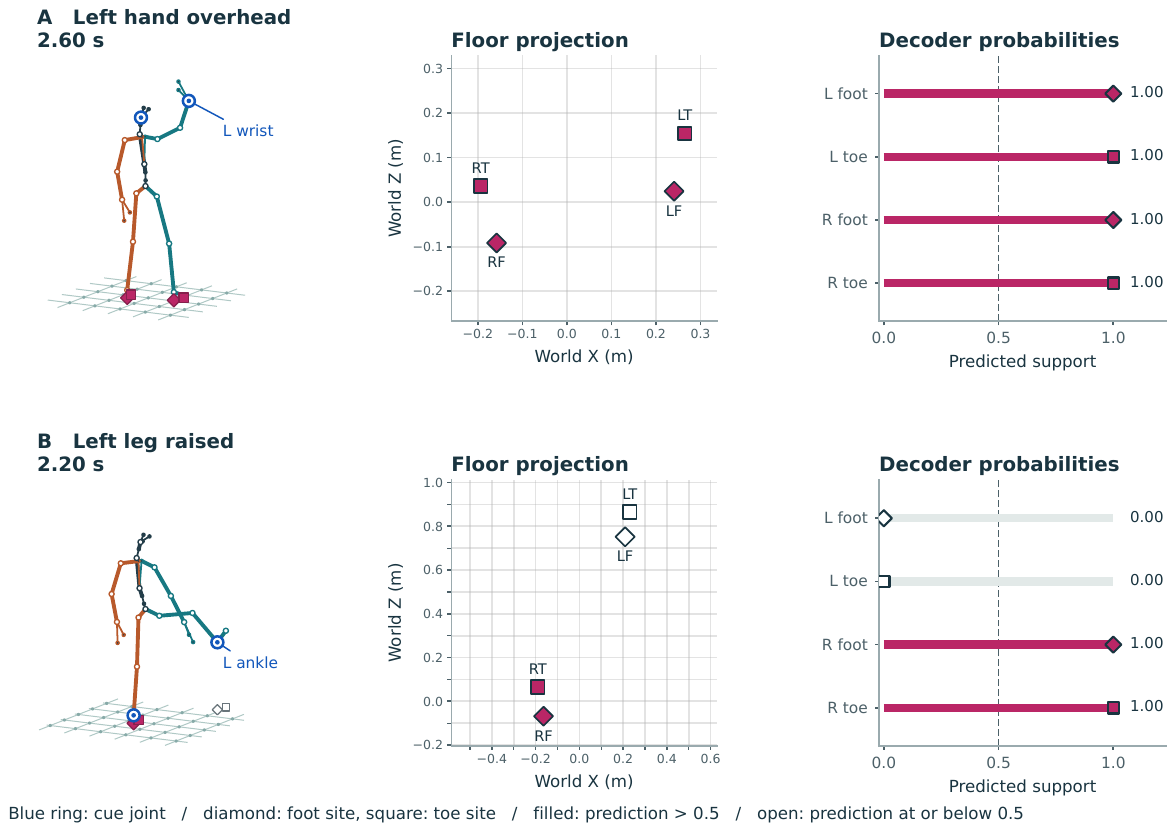}
\caption{Reading individual contact sites at the highlighted frames of A and E. Left: actual FK skeleton; rings emphasize the cue joints. Middle: orthographic world-XZ view of the four foot sites on a finer 10\,cm grid (LF/LT/RF/RT: left foot/toe, right foot/toe). A raised foot is projected vertically onto the grid for comparison; it is \emph{not} moved to the floor in the animation. Right: the four decoder probabilities at that same frame, printed to two decimals. In E the left ankle is raised while the right foot and toe are predicted in support. A high probability is not proof of stationary ground contact.}
\label{fig:contactdetail}
\end{figure}

\begin{figure}[!htbp]\centering
\includegraphics[width=\linewidth]{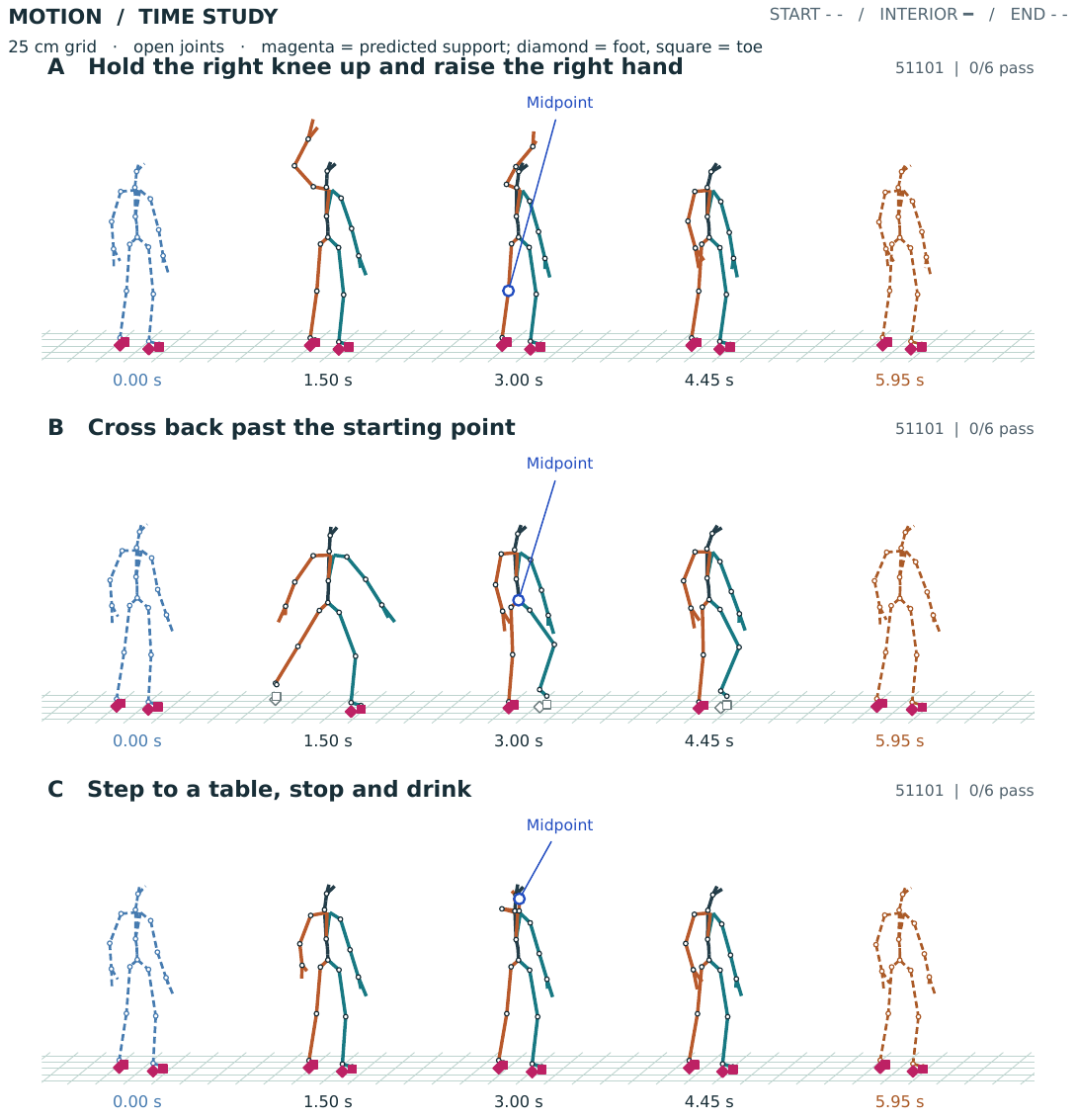}
\caption{Three further Mandarin directions: same first seed (51101), not a best-of-six selection. All six seeds failed each respective partial cue test. The solid centre pose is at 3.00 s regardless of the requested event. The callout marks the right knee, pelvis or right wrist; it does not certify that the action succeeded. Time spacing here is illustrative, not world distance.}\label{fig:challenges}
\end{figure}

Figure~\ref{fig:contactdetail} shows how predicted support differs from physical contact. See Figure~\ref{fig:overlays} for common-world overlays of three takes.
\FloatBarrier
\paragraph{Where do the cues fail?}
No eligible take satisfied the opposite-order move-then-lift test, either simultaneous right-knee/overhead-hand test, the cross-back-past-origin test, or the move-to-table/drink test. Figure~\ref{fig:challenges} shows three of these failures.

\begin{figure}[htbp]\centering
\includegraphics[width=\linewidth]{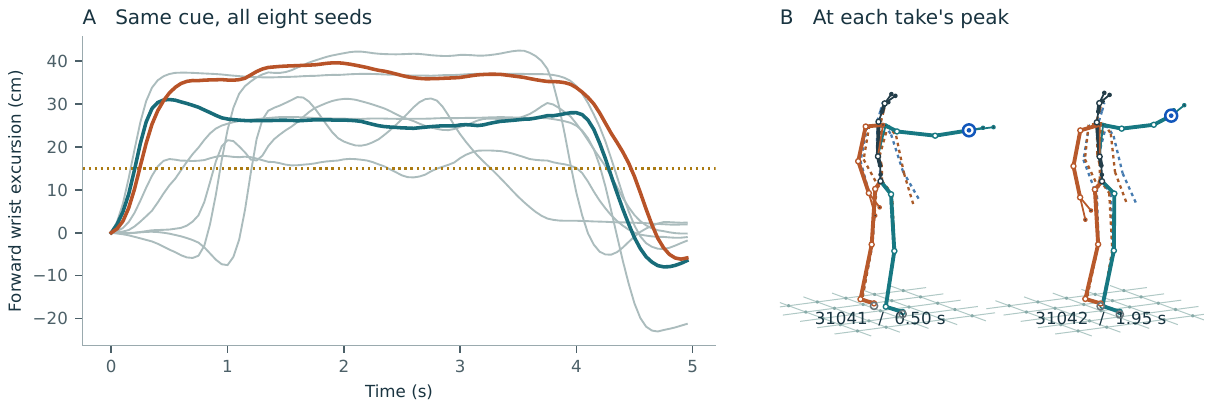}
\caption{Primary generator, DDIM16, no IK: one English stationary left-hand reach, eight seeds. Dotted line: the excursion threshold in Eq.~\eqref{eq:reach}. Teal and rust curves highlight seeds 31041 and 31042. On the skeletons these colors denote limb side; dashed blue and rust show the first and final poses in each take\textquotesingle{}s fixed camera. The 25\,cm grid and hollow near-floor toe rings follow Figure~\ref{fig:takes}.}\label{fig:reach-seeds}
\end{figure}

\paragraph{An example of what the diversity statistic measures.}
Let $w_i$ and $s_i$ be the left wrist and shoulder, and $f_i$ the forward unit vector inferred from the hips and initial toe orientation. The plotted excursion is
\begin{equation}
 e_i=(w_i-s_i)^\top f_i-(w_0-s_0)^\top f_0 .
 \label{eq:reach}
\end{equation}
This removes common translation and uses the actor's direction rather than the camera axis. Figure~\ref{fig:reach-seeds} displays all eight takes, not just two favorable seeds. One take reaches quickly and relaxes; another peaks later. The pictured poses are sampled at their respective maxima, not synchronized reference frames. The 15\,cm requirement is only one part of the cue test: the left peak must also exceed the right by 5\,cm and net pelvis drift must stay within 25\,cm.

\FloatBarrier
\section{Physical and timing diagnostics}\label{app:diagnostics}

\subsection{Shared English panel: prompts, timing and geometric measures}
\label{app:panel}
A larger library of training captions does not by itself imply a wider range of generated motions. We compare PocketTAKE with the released \href{https://huggingface.co/nvidia/ARDY-Core-RP-20FPS-Horizon40}{ARDY-Core40}~\cite{ardy} and Kimodo-SOMA-RP-v1~\cite{kimodo} on 12 English instructions with eight shared seed identifiers each. Three instructions come from the preview panel. Nine were selected by action, before scoring, from the teacher-caption inventory: backward walking, a lateral foot return, left turning, a knee lift, bending both knees, right stepping, a diagonal run, seated clapping and a diagonal jump. These are development captions, not held-out proof of generalization. We use a fresh Qwen embedding for each original sentence and feed the same sentence through the LLM2Vec encoder in the ARDY release with the Llama-3 base, MNTP adapter and supervised adapter (CPU FP32, encoder batch one) for both external models.

We keep wording identical across models; we do not optimize it separately for each. In particular, our panel uses imperative directions, whereas Kimodo recommends captions that begin with the subject~\cite{kimodo}. A paired rephrasing test would be needed to distinguish sensitivity to wording from motion capability.

We generate a complete five-second clip, unconstrained and without foot locking. PocketTAKE and Kimodo each use 16 single-conditional steps. ARDY uses native 20\,Hz Core27, released separated guidance (2,2), and its full-clip autoregressive path with three successive 40-frame horizons, cropped to 100 frames; we test 10 and 4 evaluations per horizon. It does not receive an oracle history. We compare the same anatomical landmarks, without retargeting either body. Kimodo joints are interpolated from 30 to 20\,Hz. Timing is for delivered world joints on one RTX 3060, with cached embeddings, synchronized CUDA, three warmups and 96 timed deliveries per configuration. It is not time to ARDY's first playable horizon.

For each frame we express the directions of the upper arms, forearms, thighs and shins in pelvis-yaw coordinates. Unit directions suppress bone-length differences and global travel. Averaging and renormalizing in five-frame bins produces 20 coarse poses per clip. The distance between two clips is the mean angle between corresponding limb directions at corresponding bins. \emph{Seed spread} averages all 28 within-prompt seed-pair distances, then weights the 12 prompts equally. \emph{Prompt spread} averages between-prompt distances at matched seed identifiers. \emph{Excursion} measures within-clip range: for each limb, take the 90th percentile of the angle between two distinct time bins, then average limbs and clips. These angles are descriptive, not errors with an optimum. Timing variation still contributes; averaging attenuates, but cannot remove, jitter.

To distinguish consistent actions from noisy variety we classify each motion by its closest class-average pose sequence, withholding the query seed from \emph{all} classes. This measures geometric separation within a generator, not semantic retrieval against real motions. Independently, one fixed kinematic cue per instruction checks a requested component (for example, forward travel followed by a stop). It does not verify all words, hand shape, timing or repetitions. We also compare seed spread using only seed pairs for which \emph{both} models pass the cue, have at least 20 near-ground toe pairs, and skate on at most 20\% of eligible pairs. We record the retained prompts and repeat at 10\% and 30\%; a conditional result on fewer prompts is not a population estimate. These are not the learned-feature Diversity or MultiModality scores of HumanML3D~\cite{humanml}.

\paragraph{Sensitivity of conditional spread.}
PocketTAKE has greater same-prompt seed spread than ARDY~4 on 7 of 12 prompts and than Kimodo~16 on 5, but exceeds ARDY~10 on only three. All three mean differences are negative, but only the ARDY~10 comparison keeps its sign when any one prompt is omitted; against ARDY~4 it turns positive when foot return or diagonal running is omitted, and against Kimodo when knee bending is omitted. Conditioning the comparison on passing the cue and the 20\% skate threshold retains six prompts for ARDY~10 (walk-stop, left-hand reach, right turn, left turn, knee lift and diagonal jumping), six for ARDY~4 (walk-stop, left-hand reach, right turn, left turn, knee lift and diagonal running) and five for Kimodo (left-hand reach, right turn, left turn, knee lift and diagonal running), but not necessarily the same seed pairs. Against ARDY~4, the mean spread is $8.60^\circ$ versus $6.41^\circ$ (101 matched pairs); against Kimodo it is $8.06^\circ$ versus $7.56^\circ$ (96). Against ARDY~10 the ordering reverses: $7.25^\circ$ versus $11.11^\circ$ (101). At skate caps of 10\% and 30\%, the PocketTAKE-minus-ARDY~10 difference changes from $-2.05^\circ$ (84 pairs) to $-4.07^\circ$ (123); the ARDY~4 difference stays positive and the Kimodo difference changes sign. Pairs sharing a seed are not independent observations.

\subsection{Physical quality and timing protocol}
DDIM64 is the largest compute budget; DDIM8 and DDIM16 test less expensive settings. We measure physical quality and latency at every budget. For the budget study we reuse 10 curated Mandarin prompts and two fixed seeds per prompt (20 paired generations), at 100 frames with unit classifier-free guidance (CFG) and batch size one, without kinematic constraints. Prompts cover walking, lateral steps with upper-body movement, backward stepping, turning, and stationary gestures. This is a diagnostic suite, not a representative independent benchmark or a test of English/Chinese parity. In particular, a small ratio on a stationary clip does not establish that the requested motion was performed.

Following the height and speed thresholds in \href{https://github.com/nv-tlabs/kimodo/blob/main/kimodo/metrics/foot_skate.py}{Kimodo's implementation}~\cite{kimodo}, our statistic pools all adjacent toe pairs whose endpoints are both below 5\,cm; a pair is counted as sliding when its speed is over 20\,cm/s. We report the full 3D speed convention and a horizontal-only check with the same denominator. We report coverage relative to all 3,960 possible toe pairs at each budget. Coverage, direction, displacement, and alternating swing are useful alongside skate rate: raising a foot or remaining still can decrease the numerator without improving an intended step. The alternation diagnostic counts switches in which foot is higher, using a 2.5\,cm separation sustained for two adjacent frames; it is not a manually annotated step count.

Efficiency is measured in FP32 with cached embeddings on a Tesla V100-SXM2-16GB. We warm each budget with three calls, then time 60 calls per budget (three interleaved passes over 20 paired samples). CUDA is synchronized before and after the timed call, which includes the whole sampler, codec decode, and FK; it excludes text encoding, startup, host copy of the generated array, motion correction, and rendering. Peak allocated memory includes resident model tensors. Warm latency to a complete clip should not be called end-to-end prompt latency or first-frame latency.

\subsection{Sampling budget and reconstruction}
\begin{figure}[t]
\centering
\includegraphics[width=\linewidth]{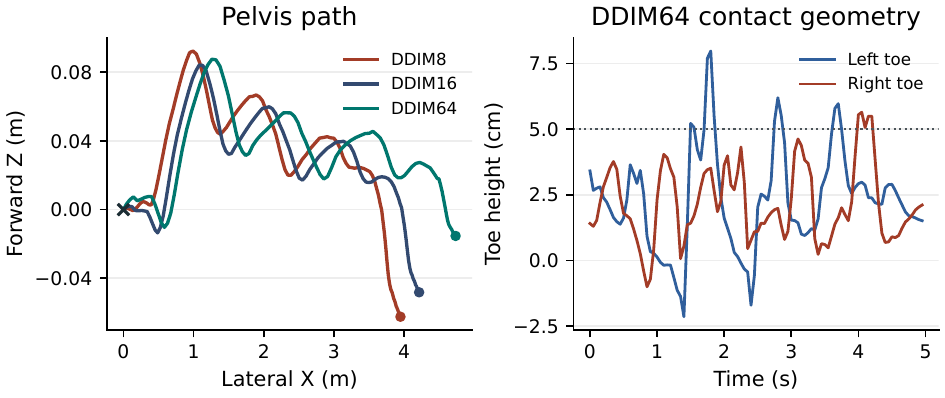}
\caption{Same Mandarin instruction (``take three steps to your left while lightly shrugging'') and same seed (93041), with the EMA held fixed. Left: pelvis trajectory, with independent axis scales to expose small forward displacements. Right: toe heights at the largest budget, DDIM64. Traces show raw output; the dotted line is the 5\,cm gate used to define near-ground frames, not a contact label.}
\label{fig:traces}
\end{figure}

\paragraph{Why the denominator matters.}
For toe $h$ and adjacent frames $i,i+1$, define $g_{ih}$ to be one when both toe heights are below 0.05\,m. Let $q_{ih}$ indicate that the corresponding three-dimensional speed exceeds 0.20\,m/s. The two quantities reported together in Table~\ref{tab:budgets} are
\begin{equation}
 S_{\rm pool}=\frac{\sum g_{ih}q_{ih}}{\sum g_{ih}},\qquad
 C_{\rm near}=\frac{\sum g_{ih}}{N_{\rm pairs}} .
 \label{eq:skatemeasure}
\end{equation}
Sums also run over clips. A clip with many eligible pairs contributes more to $S_{\rm pool}$; averaging per-clip fractions instead gives each take one vote. Neither statistic uses the teacher's contact labels. Figure~\ref{fig:traces} plots the height gate against the actual toe signals.

On the two lateral takes the pooled rate rises from 43.75\% at DDIM16 to 48.31\% at DDIM64, while mean net displacement grows from 3.74 to 4.06\,m. Figure~\ref{fig:traces} plots one such take. More travel does not establish that the requested steps were completed.

The pooled counts at 8, 16, and 64 evaluations are 753/3819, 269/3840, and 257/3769. When each of the 20 clips receives equal weight instead of each eligible pair, the means are 20.80\%, 7.39\%, and 7.69\%: DDIM16 and DDIM64 exchange rank. Every clip had eligible toe pairs. To test sensitivity to prompt composition, we removed each prompt in turn, dropping both seeds at all budgets, then recomputed the pooled rates. Moving from 8 to 16 lowered skating in all ten subsets (8.40 to 14.19 percentage points). Moving from 16 to 64 ranged from a 0.36-point decrease to a 0.01-point increase. These descriptive ranges are not population confidence intervals: prompts were curated and consecutive frame pairs are correlated.

Two additional measurements delimit these results. The frozen codec's reconstruction with reference roots measures 0.220\,cm mean FK error across 72 clips (8,422 frames), versus 0.344\,cm for the earlier same-width codec in the compatibility audit. Feeding its old latents to the new decoder instead gives 2.835\,cm, showing that equal width does not imply a transferable latent space. This is a comparison of complete codec checkpoints, not a controlled ablation of the refinements or evidence of better free generation. The separate fixed \emph{denoising} validation yields 11.64\,cm mean FK without constraints and 9.39\,cm with fixed constraints. Neither measurement is a reference-matching score for DDIM64 free generation.

\subsection{A same-device comparison with Kimodo}
\label{sec:peer}
We selected every originally English instruction in the existing preview panel, before inspecting baseline outputs: \emph{Walk forward at an easy pace, then stop}; \emph{Stay in place and reach straight forward once with your left hand}; and \emph{Turn to your right in place without walking away}. Each used two seed identifiers shared across models; different latent shapes mean that identical seed identifiers do not imply identical noise tensors. Both models use cached embeddings from their own text encoder, their native skeleton geometry in metres (SOMA30), five seconds, batch one, FP32, and no constraints, correction or IK. We sample Kimodo-SOMA-RP-v1~\cite{kimodo} at its native 30\,Hz and PocketTAKE at 20\,Hz. To compare skating we linearly interpolate world joints onto the same 100 timestamps from 0 to 4.95\,s; native-grid rates expose interpolation sensitivity.

All runs used the same RTX 3060. Each setting received three warmups and 18 synchronized timings in three shuffled passes over its six clips, ending at world joints. Both encoders were outside the timed region. Each implementation used its working runtime (PyTorch 2.6/CUDA 12.4 for PocketTAKE and 2.11/CUDA 13.0 for Kimodo). Kimodo \emph{guided} uses the local teacher configuration's separate text/constraint weights of (2,2); \emph{unit} uses (1,1) with the same batched guidance code. With no constraints, \emph{single} calls the text-conditioned denoiser only. This is the closest latency comparison to PocketTAKE's CFG~1. Equal sampler iterations need not have equal compute; these numbers characterize the tested implementations, not a hardware-independent architecture speedup.

\begin{table}[tb]\centering\small
\begin{tabular}{lrrrrr}\toprule
Model / steps & Skate (20 Hz) & Coverage & Native skate & P50 / P95 (ms) & MiB \\
\midrule
PocketTAKE 16 & 5.3\% & 92.8\% & 5.3\% & 403 / 406 & 616 \\
Kimodo 16 single & 7.5\% & 89.0\% & 8.3\% & 484 / 487 & 1140 \\
Kimodo 16 unit & 7.5\% & 89.0\% & 8.3\% & 1028 / 1029 & 1161 \\
Kimodo 16 guided & 10.0\% & 80.6\% & 10.3\% & 1028 / 1035 & 1161 \\
Kimodo 100 guided & 8.3\% & 86.3\% & 9.1\% & 6567 / 6574 & 1161 \\
\bottomrule\end{tabular}
\caption{Same RTX 3060, six English generations per configuration, raw output. Skate pools near-ground toe pairs. Coverage is their fraction of all pairs. Native rates use each model\textquotesingle{}s own frame grid. Timings exclude text encoding; memory is peak allocated by PyTorch, not whole-device memory.}\label{tab:peer}\end{table}
\begin{table}[tb]\centering\small
\begin{tabular}{lrrrrr}\toprule
& \multicolumn{2}{c}{Walk, then stop} & \multicolumn{2}{c}{Stand and reach} & Turn in place \\
Model / steps & Forward (m) & End (m/s) & Reach (cm) & Drift (cm) & Rightward (deg.) \\
\midrule
PocketTAKE 16 & 3.25 & 0.02 & 45.4 & 2.9 & 91 \\
Kimodo 16 single & 4.48 & 0.13 & 47.7 & 2.4 & 91 \\
Kimodo 16 unit & 4.48 & 0.13 & 47.7 & 2.4 & 91 \\
Kimodo 16 guided & 9.67 & 0.16 & 46.8 & 2.5 & 103 \\
Kimodo 100 guided & 5.83 & 0.20 & 48.0 & 3.6 & 93 \\
\bottomrule\end{tabular}
\caption{What the three instructions produced (two-seed means, common 20 Hz grid). Forward displacement is measured in the initial facing direction; end speed averages the last 0.5 s. Reach is peak forward excursion of the left wrist relative to its shoulder and initial pose; drift is net pelvis displacement. Turn integrates pelvis yaw towards the actor\textquotesingle{}s right. No target distance or turn angle was specified.}\label{tab:cues}\end{table}

At 16 single-conditional steps the latency difference is 81\,ms, not the 625\,ms gap to the guided baseline (Table~\ref{tab:peer}). PocketTAKE also allocates about 46\% less peak memory on the motion path. On the common grid, walking and turning give 10.29\% and 6.57\% skating with PocketTAKE, versus 17.74\% and 8.08\% with single-pass Kimodo; both score zero on stationary reaching. Walking distances differ (3.25 vs.\ 4.48\,m), so the comparison does not isolate gait quality at matched speed. Table~\ref{tab:cues} shows that both turn right by roughly a quarter turn; Kimodo reaches slightly farther with less pelvis drift on the reach instruction. There is no prescribed reach amplitude. We report these trade-offs without fitting an aggregate score. Kimodo contributed synthetic training data and these are development prompts, not a blind, independent test of generalization.

\subsection{Reference support and display correction}

On the previously archived DDIM16 panel, the same primary checkpoint had a 7.01\% raw skating ratio; a much earlier, independently initialized 40,500-update generator had 11.41\% under matched inference. The two training histories differ, so this is not an architectural ablation. Applying motion correction to all 20 generated clips increases aggregate skating to 8.28\%; using only the single correction that passes the pre-existing geometric checks and retaining the others gives 6.41\%. These checks cover displacement, support coverage, and drift, not subjective gait quality. In one lateral clip, a candidate lowers the ratio from 51.3\% to 42.7\% while the alternating-swing heuristic falls from 7 to 1. All primary results therefore remain raw, rather than presenting overlays as improvements learned by the model.

\subsection{What does the full text-to-motion path cost?}
The 616\,MiB measured on the RTX 3060 excludes the text encoder. Table~\ref{tab:resourcecontext} instead reports published HY-Motion-family measurements that include text, another laboratory's single-clip timing panel, and our own on-device fresh-text measurement.
\begin{table}[htbp]\centering\small
\begin{tabular}{@{}llrr@{}}\toprule
Configuration & Hardware / clip & Time (s) & Memory\\\midrule
\multicolumn{4}{l}{\emph{Fresh text included, batch one; external, TACD Table 19~\cite{tacd,hymotion}}}\\
HY-Motion 1B, 50 steps & L40 BF16 / 6.5\,s & 2.077 & 17.63 GB\\
HY-Motion Lite, 50 & same & 1.476 & 16.54 GB\\
TACD (HY-Motion), 8 & same & 0.268 & 2.62 GB\\
\midrule
\multicolumn{4}{l}{\emph{External single-clip medians; RawMo Table 11~\cite{rawmo,momask,mld}}}\\
RawMo & RTX 4090 / up to 196 frames & 0.594 & n.r.\\
MoMask & same & 0.086 & n.r.\\
MLD & same & 0.145 & n.r.\\
\midrule
\multicolumn{4}{l}{\emph{Our warm five-second body-and-finger delivery, batch one}}\\
PocketTAKE, 8, fresh Mandarin & SD 8 Gen 1 CPU+HTP & \textbf{2.421} & \textbf{5,011 MiB}\\
PocketTAKE, 8, cached cue & same & \textbf{0.498} & 454 MiB\\\bottomrule
\end{tabular}
\caption{Different measurement scopes, not a speed or memory ranking. L40 memory is the source's peak GPU allocation for text plus sampling. RTX 4090 rows report the cited panel's single-clip protocol; fresh-encoder accounting and peak memory are not established here (n.r.: not reported in that table). Phone memory is peak process RSS, not GPU allocation or total device memory. Only the phone rows here explicitly include our finger-completion stage. Bold identifies our headline results, not column minima.}\label{tab:resourcecontext}
\end{table}
Evidence for a smaller \emph{motion path} comes from Table~\ref{tab:divtime}: 616\,MiB against 889\,MiB (ARDY) and 1,139\,MiB (Kimodo) on the same RTX 3060. Our separate end-to-end result is a complete take from fresh Mandarin on a phone without a discrete GPU. There is no matched fresh-text experiment establishing lower memory or latency than all competitors. TACD also illustrates how changing the text encoder changes the resource budget.

\subsection{From the body model to a complete take on a phone}
\label{sec:edge}
\paragraph{Body path, CPU only.} We exported a second checkpoint of the same architecture (mobile export, averaged weights at update 106,500; same frozen codec) to ONNX Runtime Android 1.20.0 \cite{ortmobile,ortquant}. This experiment tests execution and numerical fidelity, not the quality of the primary checkpoint evaluated above. On a OnePlus 10 Pro NE2210 (Android 13, Snapdragon 8 Gen 1, 12 GB LPDDR5), the CPU comprises one Cortex-X2 up to 2.995 GHz, three A710 up to 2.496 GHz and four A510 up to 1.786 GHz. These are device-reported caps, not sustained clocks. The phone launched in 2022 \cite{oneplus10}; in this CPU experiment neither its Adreno 730 GPU nor its Hexagon accelerator was used. We measured application throughput rather than inferring CPU performance from accelerator TOPS.

\begin{table}[tb]\centering\small
\begin{tabular}{lrrrr}\toprule
Motion path & Steps / threads & Warm (s) & Wall/playback & Peak RSS (MiB)\\\midrule
FP32 & 16 / 4 & 1.166 & 0.233 & 1,095\\
Body FFN INT8 only & 16 / 4 & 1.139 & 0.228 & 899\\
Dynamic INT8 denoiser & 16 / 2 & 0.684 & 0.137 & 465\\
FP32 & 8 / 4 & 0.699 & 0.140 & 1,096\\
Dynamic INT8 denoiser & 8 / 4 & 0.549 & 0.110 & 467\\\bottomrule
\end{tabular}
\caption{OnePlus 10 Pro, CPU only. Each call yields the complete 100-frame take, including codec decode and forward kinematics. Medians over three fixed conditions following a warmup; RSS is process high-water memory, not desktop GPU memory. A ratio below one means faster than playback, not streaming or instant response.}\label{tab:mobile}
\end{table}

The fastest body-only CPU configuration in Table~\ref{tab:mobile} took 529, 556 and 549 ms for a lateral shrug, a squat and a walk-stop, respectively: about 9.1 seconds of animation per second of computation. Text conditioning was already available; model loading, rendering, foot locking and motion correction were outside the clock. Denoiser activation distributions can change with the noise level~\cite{qdiff}. To distinguish numerical changes from the effect of reducing the number of steps, we also compare each quantized run with FP32 at the same step count. FP32 DDIM16 is the fidelity reference. Dynamic INT8 at eight steps raised horizontal toe skating on the lateral take from 55.2\% to 65.3\% versus same-step FP32. Across the three takes its largest clip-mean joint deviation from the same-step PyTorch reference was 2.17 cm; selective Body FFN INT8 at sixteen steps stayed within 0.32 cm. These are deployment differences, not errors against ground truth. The larger test of thermal endurance, first-call latency across devices and sustained mixed workloads remains open.

A newer handset need not win under a different power policy. The OnePlus 12 PJD110 (Snapdragon 8 Gen 3, 24 GB; one X4, five A720 and two A520 cores \cite{oneplus12}) delivered FP32 DDIM16 in 1.241 s with four threads on the A720 group; two default-scheduler runs gave medians of 2.479 and 2.062 s. The X4 ceiling observed during inspection was only 1.48--1.71 GHz. The two phones were not tested under matched thermal conditions. Neither model uses unconstrained timing as a proxy for phone-side constrained generation.

\begin{figure}[htbp]\centering
\includegraphics[width=.98\linewidth]{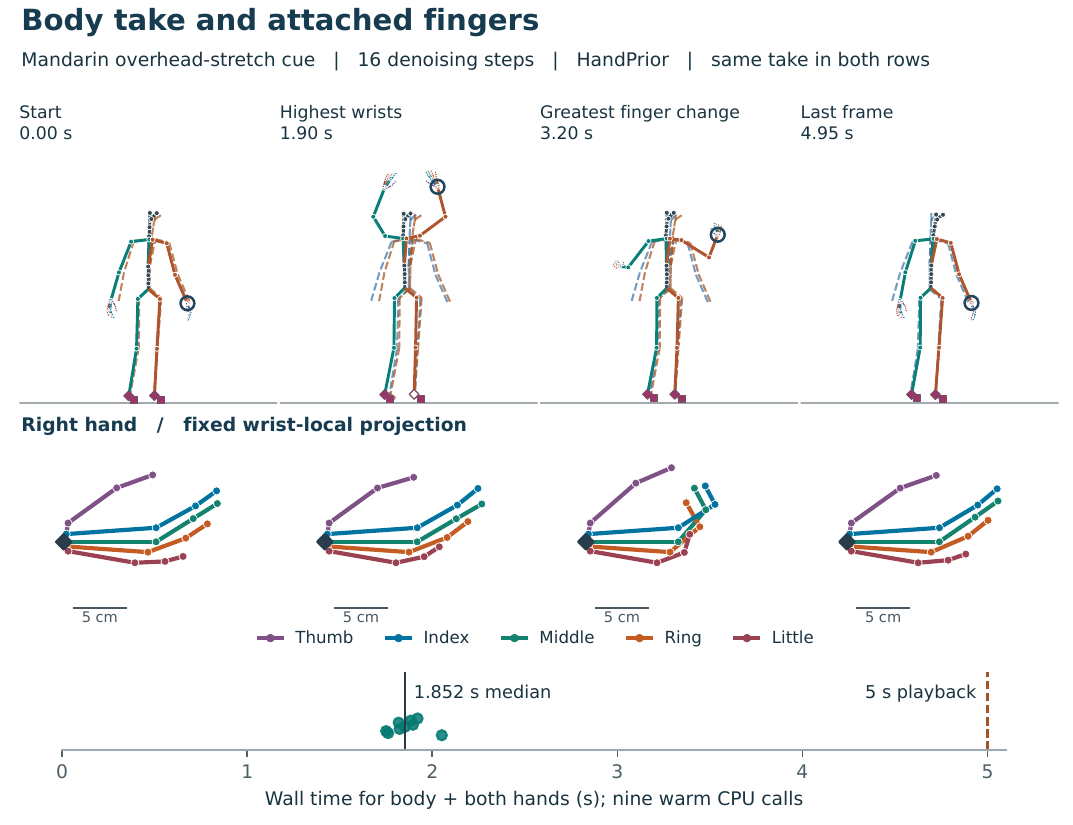}
\caption{Body-conditioned finger completion from a generated overhead stretch.
The blue and rust dashed body silhouettes mark the start and end; the solid observed pose preserves its original time and world origin. The enlarged right hand is shown in a fixed wrist-local view: wrist rotation
or arm elevation alone cannot produce the visible changes in finger shape.
Colors identify digits; circles mark joints. Heel/toe diamonds and squares
are filled when the decoder contact probability exceeds 0.5. Coarse hand
endpoint markers are hidden where the articulated hand is drawn.
Timings below the poses are from
the three-cue CPU test, not inferred from the illustration.}
\label{fig:handprior}
\end{figure}

\paragraph{Adding the fingers.}
The body checkpoint controls the wrists, not the individual finger joints.
We use each generated take to condition the released HandPrior body-to-hand
model~\cite{handprior} and return a synchronized finger track without
retraining the generator. A five-second DDIM16 take with both hands took
1.852\,s on a four-thread Xeon CPU (warm median, cached Mandarin condition).
Figure~\ref{fig:handprior} shows a generated take and its individual digits;
Appendix~\ref{app:hands} gives the interface and timing boundaries.
On the OnePlus 10 Pro, with the cue already encoded, all nine INT8 DDIM8
calls returned both tracks within two seconds (1.808--1.994\,s). At FP32
DDIM16 the slowest of nine took 2.571\,s. The hand stage ran after the
body on the same CPU, not on another device. For a new instruction there
is an additional cost: Table~\ref{tab:handphone} compares the cached
and freshly encoded paths for the official hand schedule. A counterbalanced
follow-up in Table~\ref{tab:handbudget} includes a third path, with no
text or pose input, and isolates the effect of reducing hand-network
calls. These times are to a complete take, not to a first animation frame.

The paired CPU/Hexagon timings in Table~\ref{tab:phonehtp} use an updated runtime and hand schedule. Do not subtract the older CPU body-only latency from the newer whole-pipeline measurement to infer hand cost.

\begin{figure}[htbp]\centering
\includegraphics[width=\linewidth]{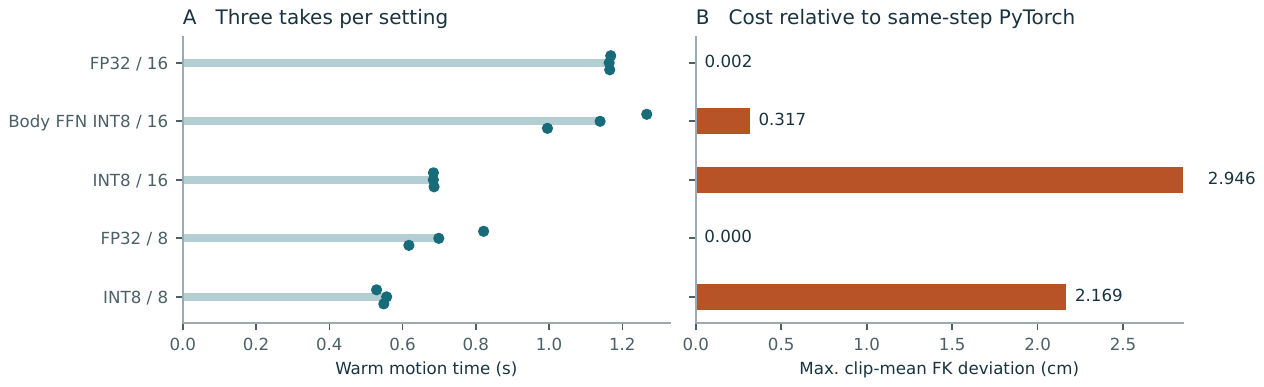}
\caption{Mobile export on OnePlus 10 Pro CPU. Left: three warm per-take times, bar to the median. Right: the largest of three clip-mean joint deviations from same-step PyTorch; not a worst-joint error or an error against ground truth. Both panels refer to the same settings in Table~\ref{tab:mobile}.}\label{fig:edge-cost}
\end{figure}

Figure~\ref{fig:edge-cost} provides a different application test. For the same three phone inputs, a shorter elapsed time is not necessarily a smaller deviation from the corresponding desktop computation. Only the deviation panel compares geometry; neither panel tests instruction following. Table~\ref{tab:mobile} gives memory and CPU thread counts.

\FloatBarrier
\FloatBarrier
\section{From wrist motion to articulated fingers}
\label{app:hands}
The same body take can be exported with or without articulated hands. Our
interface leaves the SOMA30 root, wrists and heel/toe contacts unchanged.
HandPrior~\cite{handprior}, a separately trained third-party model, sees the
body motion, not the prompt. We do not claim the hand prior as our method
or use its predictions as finger ground truth.

\paragraph{One physical clock, two skeletons.}
For a non-root joint $j$, convert generated global rotations $G_{t,j}$
to local rotations $G_{t,\pi(j)}^\top G_{t,j}$, where $\pi(j)$ is its
parent. Map these to the prior's 24-joint body template, convert pelvis
positions from metres to centimetres, and resample from 20 to 30\,Hz
(shortest-arc spherical interpolation for rotation, linear for translation;
hold the last sample at the boundary). The released prior yields 19 rotation
tracks per hand including its wrist. We discard both predicted wrists and
compose intermediate palm rotations into the first phalanges. After
resampling onto the original timestamps, the result has five three-joint
fingers per hand: $2\times5\times3\times6=180$ local rotation channels per
frame. They attach beneath the original wrists; foot contacts are not
finger contacts. Neither a larger body token nor another body-denoising
pass is needed.

\paragraph{A timed serial composition.}
We generated a right-hand wave, a step/reach/sip cue and an overhead stretch
from cached Mandarin vectors using the primary generator and its frozen
codec (DDIM16, CFG 1, FP32, batch one). Each take has 100 output frames.
The unmodified CPU TorchScript hand model adds 7,718,372 parameters
(5.0\% relative to generator plus codec); its file is 29.8\,MiB, not a
measurement of peak RAM. On an Intel Xeon E5-2690 v4 with four PyTorch
threads, we ran one joint warm-up followed by three passes over the three
cues. The nine sequential calls took 1.750--2.051\,s, median 1.852\,s
for five seconds of animation (2.70 times playback). The medians of the
body and hand stages were 0.991 and 0.843\,s; medians need not add.
The clock runs from cached conditioning through sampling, decode, body FK,
retargeting, hand inference and assembly of the two rotation tracks.
It excludes model loading, online text encoding, rendering and file I/O.
There was no IK, GPU, parallel execution of the two models, or handset timing
in this experiment.

\paragraph{What the demonstration establishes.}
All repeated outputs had valid rotation matrices, and the body joint positions
were identical before and after attaching the finger track. There are no
paired reference fingers, objects, or grasp labels in this probe: a sip cue
does not prove bottle contact or a correct grip. The hand stage is optional
for edge deployment. We next test the serial composition directly on Android.

\paragraph{Same-device test, from a cue to both hands.}
The OnePlus 10 Pro ran the mobile export (update 106,500), the frozen body decoder and
50 FP32 reverse-diffusion steps of HandPrior in one Android process,
four CPU threads per stage. Body output fed the hand model directly:
retarget at 30\,Hz, sample both hands, align quaternion signs, apply the
release's Gaussian temporal filter ($\sigma=1.5$ hand frames), and map
back to 100 frames at 20\,Hz. We tested the same three Mandarin cues as
on the workstation. Each configuration ran one warm-up and three passes
over the cues. One seed pair per cue was held fixed; the three passes
measure timing variability, not nine independent performances.
The cached path reads a 2,560-dimensional vector. The fresh-text path
tokenizes the original Mandarin string and computes that vector with
Qwen3-Embedding-4B (Q4\_K\_M) and the deployment LoRA on the same CPU
for every call. Quantized online vectors need not be identical to the
cached ones. Both paths start with a fixed body-noise fixture and draw
the hand noise on the phone. Model startup, output-file writes, rendering
and IK are excluded from the warm clock.

\begin{table}[htbp]\centering\small
\begin{tabular}{llrrrrr}\toprule
Cue & Body & Text (s) & Hands (s) & Total (s) & $<5$ s & RSS (MiB)\\\midrule
Cached & INT8, 8 & -- & 1.367 & 1.868 & 9/9 & 540\\
Cached & FP32, 16 & -- & 1.379 & 2.555 & 9/9 & 1,162\\
Fresh & INT8, 8 & 2.662 & 1.792 & 4.921 & 6/9 & 3,036\\
Fresh & FP32, 16 & 2.662 & 1.410 & 5.249 & 3/9 & 3,670\\\bottomrule
\end{tabular}
\caption{OnePlus 10 Pro: time to a complete five-second body and dual-hand
take. Text, hands and total are separately measured warm medians; total
includes body sampling and FK. RSS is the process high-water mark.
The three cues contain 31, 42 and 36 tokens with the instruction prefix.
Fresh-text calls range from 4.544 to 5.429\,s (8 steps) and 4.862 to
5.672\,s (16). Measured model initialization plus the first take took
8.216 and 9.406\,s, respectively, without clearing the OS page cache.}
\label{tab:handphone}
\end{table}

\paragraph{Check against the released hand model.}
For a separate numerical check, we kept the three handset-generated body
tracks and replayed identical Gaussian noise in the phone port and the
official TorchScript model. Across 9,000 local finger rotations (three
takes, 100 frames, 30 joints), the worst difference was $0.0058^\circ$;
the largest of the three clip means was $0.00016^\circ$ after rounding
up. This is agreement with the release, not accuracy against captured
fingers. The timing runs did not use the replayed hand noise.

Figure~\ref{fig:phonehands} in Section~\ref{sec:delivery} shows the body and local finger motion for one of these CPU takes.

\FloatBarrier
\subsection{Where the phone spends time, and what can be skipped}
\label{sec:handbudget}
Parameter count understates the work of the hand prior. The body denoiser
processes 25 four-frame tokens per take. A hand denoising call runs
eight Transformer layers over 170 positions (10 history slots plus a
padded 160-frame window), and the released sampler makes 50 such calls.
For a cached cue and INT8 DDIM8 body, the FP32 hand-network calls alone
took about 1.35\,s of a 1.40\,s hand stage on the awake device.
Retargeting and output filtering are not the dominant costs.

\paragraph{A reduced-call sampler without retraining.}
DeepCache reuses intermediate features across denoising steps~\cite{deepcache};
AutoTarget studies which tensor to reuse for a given solver and
schedule~\cite{autotarget}. For the hand model, we reuse the predicted clean
hand motion and correct its accumulated contribution at the next evaluation.
This reduces network calls while retaining all 50 stochastic updates.
Let one reference hand update be
$x_{j+1}=a_j p_j+b_j x_j+s_j\epsilon_j$, where $p_j$ is the clipped
clean prediction and $j=0,\ldots,49$ indexes sampling order. We retain
the coefficients and Gaussian draws from all 50 posterior updates, but
evaluate the network only at evenly spaced integer indices including
both ends. Between evaluations $i$ and $k$, use $p_i$ in the updates.
On obtaining $p_k$, add the following correction to $x_k$ before its
posterior update:
\[
 (p_k-p_i)\sum_{j=i}^{k-1}
 a_j\,\frac{j-i}{k-i}\prod_{\ell=j+1}^{k-1} b_\ell .
\]
This replaces the held clean prediction by a linear interpolation in the
accumulated mean terms. It does not undo the approximation: $p_k$ was
evaluated on the approximate state. No second evaluation at $k$,
distillation, finger IK or change to the body sampler is involved.

\paragraph{Paired conditions and failure cases.}
On the same phone, we timed complete calls with the screen awake, default
CPU scheduling and four threads. For each body setting and input path,
we loaded one process, warmed each hand budget once, then ran the
reference and reduced budgets back-to-back for each of three seeds.
On a second pass we reversed their order: six measured calls per budget,
with the body and, where applicable, Qwen rerun for every call.
Different input paths still use separate processes, not identical clock
or thermal conditions.
The no-text path supplies a zero condition: no Qwen, cached caption, frame
pin or reference motion. It is not a test of text-free constrained completion.
For fresh Mandarin we distinguish low-memory operation from weight
prepacking, which rearranges Qwen weights at process initialization. Both
paths still tokenize and encode every string, use the deployment LoRA,
and generate the complete body and fingers. This is not a text-vector cache.
For each input and body setting we compare each finger's local SO(3)
rotation against the full 50-call FP32 hand sampler using the same
body and random draws. Our engineering tolerances per clip are mean
$\leq 1^\circ$, 95th percentile $\leq 3^\circ$ and maximum $\leq15^\circ$.
They are not perceptual thresholds. In separate screen-off, pinned-core
probes, plain ten-call prediction holding and 50-call dynamic INT8 hand
projections reached worst-clip P95 differences of $10.38^\circ$ and
$17.06^\circ$, respectively. Neither is our fidelity preset. In the awake
cached eight-step comparison, FP16 passed the angle tolerances but was
slower than FP32; fusing the eight attention blocks alone did not
reduce median hand time.

\begin{table}[htbp]\centering\small
\begin{tabular}{llrrrrrr}\toprule
Cue & Body & NFE & Ref.\ (s) & Fast (s) & Hand (s) & $<5$ s & P95 ($^\circ$)\\\midrule
None & 8 & 32 & 2.399 & 1.883 & 1.042 & 6/6 & 2.25\\
Cached & 8 & 32 & 2.403 & 1.859 & 1.031 & 6/6 & 1.36\\
Fresh & 8 & 32 & 5.088 & 4.531 & 1.036 & 6/6 & 1.47\\
Fresh (pack) & 8 & 32 & 4.261 & 3.501 & 1.173 & 6/6 & 1.53\\
\midrule
None & 16 & 40 & 3.469 & 3.161 & 1.276 & 6/6 & 1.83\\
Cached & 16 & 40 & 3.009 & 2.723 & 1.296 & 6/6 & 0.99\\
Fresh & 16 & 40 & 6.213 & 5.843 & 1.371 & 0/6 & 1.20\\
Fresh (pack) & 16 & 40 & 4.747 & 4.424 & 1.427 & 6/6 & 1.04\\
\bottomrule\end{tabular}
\caption{Awake OnePlus 10 Pro CPU. Ref.\ and Fast are directly timed medians to a complete five-second take (six calls each). NFE counts only FP32 hand-network evaluations; the body uses INT8 at 8 steps and FP32 at 16. P95 is the largest clip-wise 95th percentile of finger differences against the paired 50-call reference. A dagger denotes a row failing at least one engineering tolerance.}\label{tab:handbudget}
\end{table}

\begin{figure}[htbp]\centering
\includegraphics[width=\linewidth]{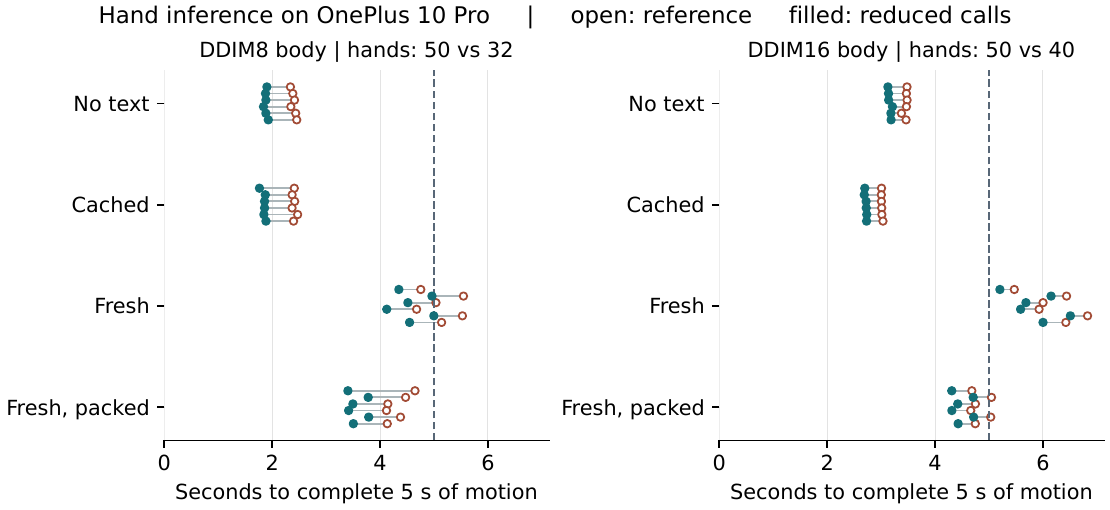}
\caption{Every timed comparison from Table~\ref{tab:handbudget}. Each
line joins two complete generations with the same input and seed, at
the same point in the pass. Left of the dashed line means the full clip
was ready in less time than it takes to play. The six pairs per row
represent timing repeats on three inputs, not six novel motions.}
\label{fig:handpairs}
\end{figure}

In the paired cached eight-step run, the hand stage fell from 1.564 to
1.031\,s; body output did not change. Across all eight selected rows
the worst clip mean was $0.722^\circ$, the worst clip P95 $2.255^\circ$
and the worst individual joint/frame $4.771^\circ$. A 32-evaluation
candidate failed on a no-text sixteen-step take (P95 $3.66^\circ$);
we therefore tested 40 evaluations for that body setting. These choices
are development-set operating points, not validated perceptual bounds.
Absolute times in the earlier Table~\ref{tab:handphone} can be lower
than later reduced-call runs; speedups use the within-process reference
in Table~\ref{tab:handbudget}.

For fresh text, prepacking cut the warm sixteen-step median from 5.843
to 4.424\,s with 40 hand calls, but raised peak process memory from 3.59
to 4.97\,GiB. Model loading plus the first reference take took 12.06
versus 21.47\,s (no page-cache flush). Packing is not numerically
transparent: across the three cues its text-vector cosine relative to
the lean path was 0.99916--0.99926; the largest clip-mean body joint
displacement between these Qwen modes was 1.33\,cm at eight body steps
and 0.68\,cm at sixteen (rounded up). This layout comparison is distinct
from the hand-only ablation, which left the paired body outputs unchanged.

\FloatBarrier
\subsection{Moving the hand denoiser to Hexagon}
The CPU measurements above require no accelerator. We repeated the five-second
task on the same handset using ONNX Runtime 1.27.0 with Qualcomm's
\href{https://github.com/onnxruntime/onnxruntime-qnn/releases/tag/v2.6.0}{QNN provider 2.6.0}.
Only the repeated hand-network forward uses Hexagon V69 with FP16 enabled;
the body denoiser, codec, FK, finger sampler updates, smoothing and any
on-device text encoding still run on the CPU. The accelerator session
disallows CPU fallback. Both arms use the same executable, models, thread
count, seeds and hand budget. The measured interval includes processor
transfers and synchronization, but not model initialization or rendering.

\begin{table}[htbp]\centering\small
\begin{tabular}{lrrrrrr}\toprule
Cue & Body & CPU & CPU+HTP & HTP P95 & Speedup & Finger P95\\
 & steps & s & s & s & $\times$ & deg.\\\midrule
None & 8 & 1.582 & 0.592 & 0.834 & 2.67 & 2.01 \\
Cached Mandarin & 8 & 1.406 & \textbf{0.498} & 0.641 & 2.82 & 1.60 \\
New Mandarin & 8 & 3.637 & \textbf{2.421} & 2.751 & 1.50 & 1.59 \\
\midrule
None & 16 & 3.301 & 1.575 & 1.779 & 2.10 & 1.95 \\
Cached Mandarin & 16 & 2.629 & 1.561 & 1.875 & 1.68 & 1.21 \\
New Mandarin & 16 & 5.347 & 4.036 & 4.520 & 1.32 & 1.29 \\
\bottomrule\end{tabular}

\caption{Complete body-and-finger generation for 100 frames. Each backend
has 18 warm timings per row: three inputs, three repetitions per process,
two processes. Process order is CPU, HTP, HTP, CPU, with a warmup in each.
CPU and CPU+HTP columns are medians; timing P95 refers to the entire hybrid
pipeline, not the accelerator alone. Finger P95 is the worst clip-wise P95
of local finger rotation differences from the matching 50-call FP32 CPU
reference, not motion-capture error. New Mandarin reruns Qwen+LoRA for
every request; only the weight layout is cached.}\label{tab:phonehtp}
\end{table}

At a fixed runtime and sampling budget we require identical body output
and compare finger rotations both to the CPU at the same budget and to the
original 50-call budget. The earlier CPU-only experiment used ORT 1.20;
its timings are not the denominator for these speedups. The benchmark
measures warm throughput of complete clips, not streaming latency or
sustained performance across handsets.

At eight steps, fresh Mandarin takes 2.421\,s with the accelerator;
0.498\,s is the cached-cue result, not the latency from a new sentence.
At sixteen steps, fresh Mandarin finishes in 4.036\,s (P95 4.520\,s).
All 18 warm requests in each hybrid setting finished before the five-second
playback deadline. Initialization plus the first fresh eight-step request
took 9.36--9.87\,s across the two HTP process launches. The largest
clip-wise finger P95 discrepancy is $0.63^\circ$ versus the same-budget
CPU and $2.01^\circ$ versus the 50-call CPU reference. In a separate
profile, all 320 hand-network executions were attributed to QNN.
The paired body and text tensors were identical within this experiment.
Relative to the earlier CPU-only hand-budget experiment, however, an individual eight-step clip's mean world-joint
difference reached 1.22\,cm with cached Mandarin and 2.24\,cm with fresh
Mandarin (which also uses a rebuilt text binary). The deployment upgrade
is not a bit-identical replacement for the earlier full pipeline.

\FloatBarrier
\section{Scope and future applications}\label{app:scope}

The primary quality results do not measure style breadth, perceived naturalness or manipulation of real objects. Training windows and captions are not necessarily distinct source recordings. A public benchmark comparison would need an overlap audit at the recording level, not just a different caption string. No current result establishes reliable scene contact or safe physical execution.

An architectural ablation of the codec would require matching latent width, quantization, data, optimization budget and reference roots, then training a matched denoiser for each frozen codec. Lower FK error in reconstruction alone cannot establish better generated gait. Phone results do not establish prolonged thermal performance.

\subsection*{Future directions}
\begin{figure}[htbp]\centering
\includegraphics[width=.94\linewidth]{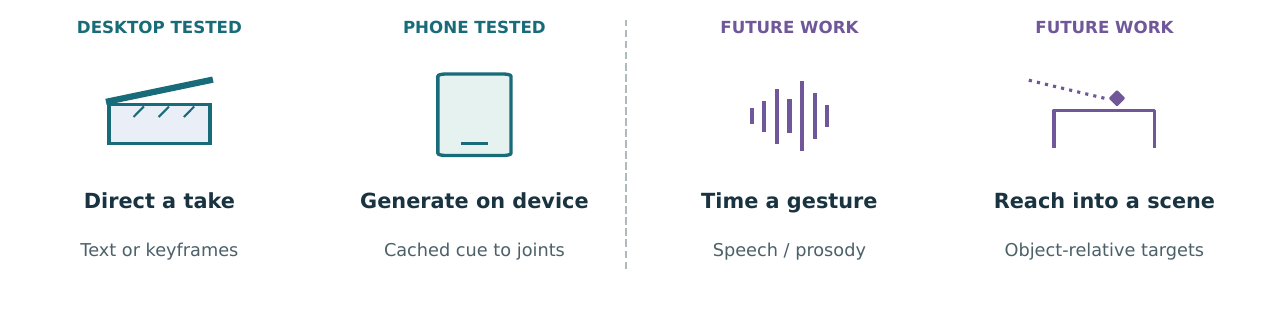}
\caption{Two demonstrated uses (left), two proposed extensions (right). The phone timing illustrated here starts from cached conditioning; Table~\ref{tab:handphone} also times fresh text. Neither speech-driven timing nor scene-perception conditioning was evaluated in this study.}\label{fig:uses}
\end{figure}

\paragraph{Motion for speech-to-speech dialogue.}
Use PocketTAKE as a motion output alongside a speech-to-speech (S2S) model, rather than putting a full motion sampler on the audio critical path. At each speech phrase, pass intent, duration and prosodic landmarks to the motion model, together with the last committed pose and recent velocity. Keep audio and motion on a shared clock; on interruption, cancel only unplayed frames. Evaluate beat alignment, listener preference, interruption-to-motion latency and seam velocity, in addition to pose error. Full-duplex dialogue and co-speech gesture models motivate this interface \cite{moshi,emage}; we have not trained or deployed this integration.

\paragraph{Scene cues and constraint completion.}
A perception front end could turn floors, obstacles, seats and reachable objects into sparse spatial targets with times, validity masks and confidence. A hand target should be relative to the object; a supporting foot should remain in world coordinates. Train on observed and withheld targets, perturb uncertain detections and keep unconstrained text examples. The model would fill missing poses rather than treat every detection as a hard pin. On held-out rooms and objects, measure penetration, target error, contact duration and text adherence, with no scene input and oracle scene input as controls. This extends the existing mask interface; it is not a claim of present scene understanding \cite{humanise,affordmotion,omnicontrol}.

\FloatBarrier
\end{document}